\documentclass[11pt,a4paper]{article}
\usepackage[T1]{fontenc}
\usepackage{lmodern}
\usepackage[margin=2.2cm]{geometry}
\usepackage{microtype}
\usepackage{etoolbox}
\usepackage{xspace}
\usepackage{authblk}

\usepackage[colorlinks,allcolors=blue!50!black]{hyperref}
\hypersetup{pdftitle={Agentic Controller Design from Quantitative and Natural-Language Feedback}}

\usepackage[authoryear,longnamesfirst]{natbib}
\usepackage{amssymb}
\usepackage{amsmath}
\usepackage{booktabs}
\usepackage{array}
\usepackage{xcolor}
\usepackage{url}
\usepackage{graphicx}
\usepackage{tikz}
\usepackage{tabularx}
\usetikzlibrary{arrows.meta,positioning,fit,backgrounds}
\usetikzlibrary{calc}
\definecolor{icebg}{RGB}{226,240,250}
\definecolor{iceln}{RGB}{62,124,170}
\definecolor{statebg}{RGB}{246,241,229}
\definecolor{stateln}{RGB}{166,136,74}
\tikzset{
  snowflake/.pic={
    \foreach \a in {0,60,120}{\draw[line cap=round] (\a:1.7mm) -- (\a+180:1.7mm);}
    \foreach \a in {0,60,...,300}{
      \draw[line cap=round] (\a:1.0mm) -- ++(\a+45:0.7mm);
      \draw[line cap=round] (\a:1.0mm) -- ++(\a-45:0.7mm);
    }
  }
}
\DeclareRobustCommand{\snowflakesym}{%
  \begin{tikzpicture}[baseline=-0.6ex]
    \pic[draw=iceln,thick] at (0,0) {snowflake};
  \end{tikzpicture}}

\def\tsc#1{\csdef{#1}{\textsc{\lowercase{#1}}\xspace}}
\tsc{WGM}
\tsc{QE}

\newcommand{\fw}{ACTA}

\newif\ifanonymous
\ifdefined\ANONYMOUS\anonymoustrue\fi
\newcommand{\nanodronevideos}{\ifanonymous are provided as supplementary material\else are available at the following link: \url{https://github.com/my-rice/acta-agentic-control/tree/nanodrone_tuning/exp01/nanodrone/artifacts/working/paper_videos/}\fi}
\newcommand{\repolink}[1]{\url{#1}}
\newcommand{\synth}{\mathcal{S}}
\newcommand{\valset}{\mathcal{I}_{\mathrm{des}}}

\newcommand{\fb}[1]{\textit{``#1''}}

\definecolor{decacc}{HTML}{0A914A}\definecolor{decmix}{HTML}{F0A300}\definecolor{decrej}{HTML}{EF4444}
\DeclareRobustCommand{\decAcc}{\tikz[baseline=-0.6ex]\fill[decacc] (0,0) circle (0.85mm);}
\DeclareRobustCommand{\decMix}{\tikz[baseline=-0.6ex]\fill[decmix] (0,-1mm)--(1mm,0)--(0,1mm)--(-1mm,0)--cycle;}

\definecolor{opicon}{HTML}{3B4A5C}\definecolor{agicon}{HTML}{237A74}
\DeclareRobustCommand{\opIcon}{\tikz[baseline=-0.5ex]{\fill[opicon] (0,0.806mm) circle (0.546mm); \fill[opicon] (-1.04mm,-0.975mm) arc (180:0:1.04mm) -- cycle;}}
\DeclareRobustCommand{\agIcon}{\tikz[baseline=-0.5ex]{\fill[agicon,rounded corners=0.325mm] (-0.975mm,-0.975mm) rectangle (0.975mm,0.52mm); \fill[white] (-0.429mm,-0.26mm) circle (0.221mm) (0.429mm,-0.26mm) circle (0.221mm); \draw[agicon,line width=0.325mm] (0,0.52mm)--(0,1.04mm); \fill[agicon] (0,1.17mm) circle (0.26mm);}}

\begin{document}
\title{Agentic Controller Design from Quantitative and Natural-Language Feedback}
\author[1]{Davide Risi\thanks{Corresponding author: \href{mailto:davide.risi@supsi.ch}{davide.risi@supsi.ch}}}
\author[1]{Cristian Brugnara}
\author[1]{Manas Mejari}
\author[1]{Marco Forgione}
\author[1,2]{Loris Roveda}
\author[1]{Dario Piga}
\affil[1]{Department of Innovative Technologies, University of Applied Sciences and Arts of Southern Switzerland (SUPSI), Istituto Dalle Molle di studi sull'intelligenza artificiale (IDSIA), Via la Santa 1, 6900 Lugano, Switzerland}
\affil[2]{Department of Mechanical Engineering, Politecnico di Milano, Via La Masa 1, 20156 Milano, Italy}
\date{}
\maketitle

\begin{abstract}
Desired closed-loop behaviours are often easier to describe in words than to encode in a scalar cost function. For example, a driver may want a vehicle to overtake earlier without making the manoeuvre too aggressive, while a drone operator may accept longer arrival times in exchange for smoother trajectories and more reliable settling. We present \fw{} (Autonomous Controller Tuning Agent), a framework in which a human expresses such preferences in natural language and a coding agent based on a large language model translates them into  modifications of the controller configuration.  At each iteration, the agent proposes a candidate based on the operator's feedback and the record of previous experiments, which is then evaluated in closed loop and inspected by the operator, whose feedback guides subsequent modifications. When closed-loop performance can be measured by a scalar cost, \fw{} supports quantitative tuning: the agent uses the cost to guide its proposals, while a predefined acceptance rule accounts for variability in controller synthesis.  \fw{} is evaluated on three case studies: (i) in-hand cube reorientation with a dexterous hand, where \fw{} tunes a reinforcement learning policy and outperforms random search and Bayesian optimization with one third of their training runs; (ii) overtaking in the CARLA driving simulator, where \fw{} tunes a model predictive controller and a path planner from qualitative driver feedback to achieve fast and cautious driving styles;  and (iii) a multi-quadrotor crossing task, where operator feedback guides trade-offs between settling performance, flight safety, and trajectory smoothness. %
\end{abstract}


\begin{figure}[!h]
    \centering
    \begin{minipage}{0.30\linewidth}
        \centering
        \includegraphics[width=\linewidth]{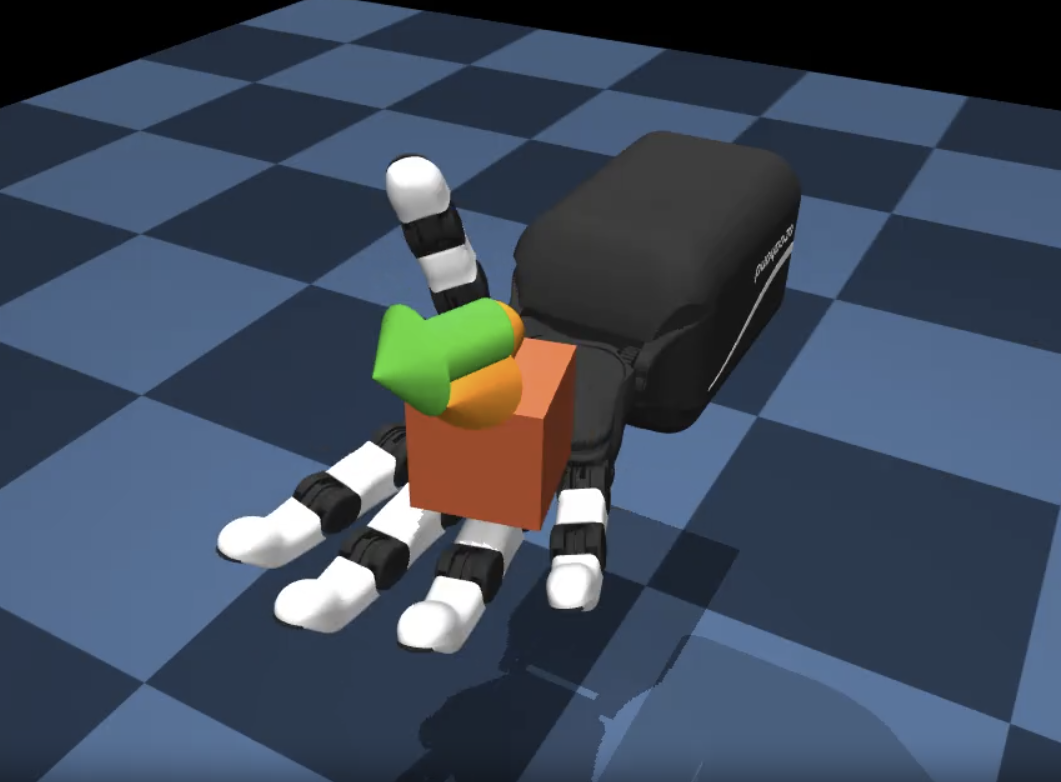}
    \end{minipage}
    \hfill
        \begin{minipage}{0.31\linewidth}
        \centering
        \includegraphics[width=\linewidth]{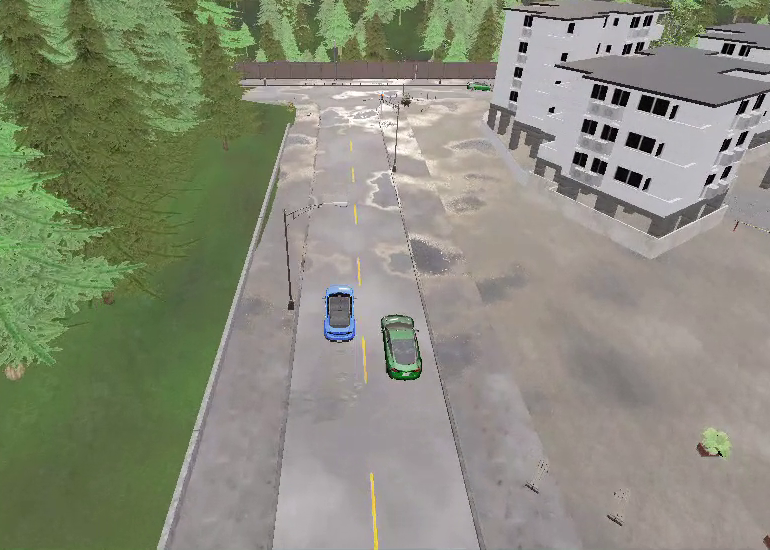}
    \end{minipage}
    \hfill
    \begin{minipage}{0.37\linewidth}
        \centering
        \includegraphics[width=\linewidth]{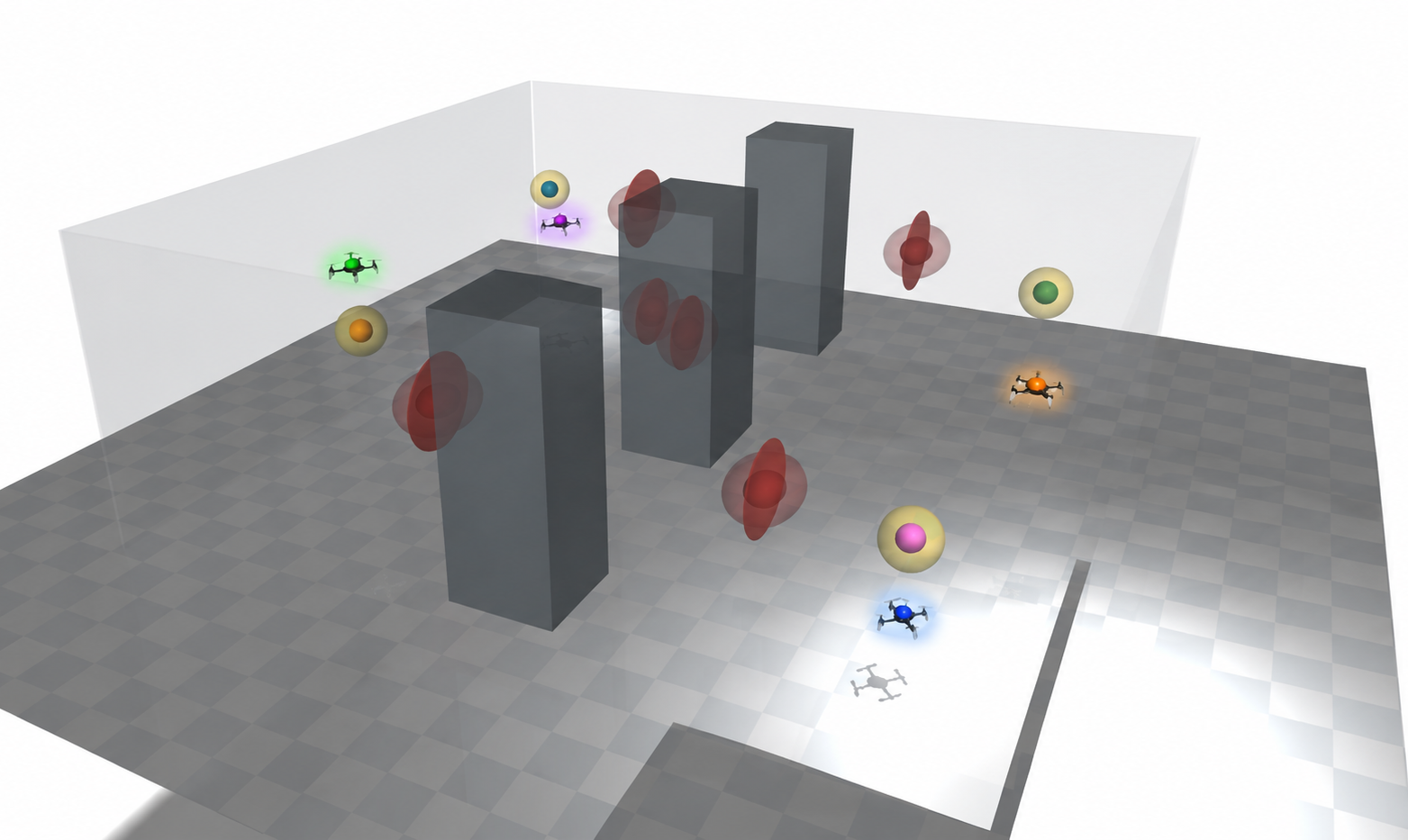}
    \end{minipage}

    \caption{\textbf{Left:} The \texttt{orca\_inhand} case study: the palm-up Orcahand v2 holding the cube in simulation. The green arrow indicates the target yaw and the orange arrow the current yaw of the cube; the two coincide when the folded yaw error is zero. 
    \textbf{Middle:} The \texttt{carla\_overtake} case study: the ego vehicle (blue) overtaking a slower vehicle (green) in the opposite lane  of the  route in CARLA Town01, with the parameters obtained after four sentences of feedback in  English from a human driver.
     \textbf{Right:} The \texttt{nanodrone} case study: a possible initial configuration of four Crazyflie 2.0 quadrotors in a simulated two-way crossing scenario. Coloured glows surround the individual quadrotors, while corresponding coloured floating orbs indicate their target positions, surrounded by yellow areas. The grey pillars, red floating hazards and the translucent arena walls represent the regions to avoid.}
    \label{fig:orca-scene}
\end{figure}
\section{Introduction}
Coding agents, \emph{i.e.}, systems built on large language models (LLMs) that read, edit, and execute code, are increasingly used to automate experimental cycles traditionally carried out by experts, from machine learning experimentation and scientific discovery \citep{mlagentbench,aiscientist,autoresearch} to reward design for reinforcement learning (RL) \citep{eureka}, classical controller design \citep{controlagent}, and system identification \citep{asia}. Controller configuration is a natural target for such agents: for feedback, optimization-based, and learned controllers alike (\emph{e.g.}, policies trained with reinforcement learning), choosing a configuration, synthesizing and running the controller, measuring its closed-loop behaviour, and revising the configuration is an expensive cycle that is still largely driven by expert judgment.

The classical way to automate this cycle is black-box optimization on a search space declared before the search starts and  explored by random search \citep{randomsearch} or by Bayesian optimization (see, e.g., \citep{marco2016automatic,PiFoFoBe19,berkenkamp2023safe} for their application in controller tuning).   %
These methods are effective when it is known in advance which parameters determine performance, over which ranges they should be varied, and the control objective can be quantified. Most of the  consequential design changes, however, are not parameter adjustments, but instead involve reformulating a reward, changing the action interface, adding information to the observations, or restructuring the controller. Such changes can be included in a pre-declared space only once they have been anticipated, at which point much of the design work has already been done. A coding agent, instead, can operate directly on the software that implements the controller, allowing  its search to extend beyond a pre-declared space of numerical parameters. Moreover, an agent can draw on information that a parametric optimizer does not use: diagnostic measurements, rendered behaviour, the history of previous experiments, and  feedback from a human operator. The last of these is what makes \emph{qualitative tuning} possible: the objective is conveyed by the operator in natural language during the search, rather than fixed in a cost function before it starts. This is important in many applications, as the desired closed-loop behaviour is not specified by a cost function but by a person, \emph{e.g.},  a driver who finds that the car waits too long before overtaking. Such statements are qualitative, relative to the behaviour just observed, and expressed in natural language, and translating them into new weights, margins, gains, or controller structures is precisely the expert judgment on which the configuration cycle relies. LLM agents can support this translation, since they combine the interpretation of natural language with knowledge of control design and the ability to act on code and parameters. Furthermore,  the desired closed-loop behaviour often involves competing objectives that no single scalar captures, so that acceptance requires the judgment of an expert.

This paper presents  an \emph{Autonomous Controller Tuning Agent} (\fw{}), a framework in which a coding agent iteratively modifies a controller implementation, in response to feedback from a human operator expressed in plain language or, when a scalar metric is available, to measured performance. The task specification, the evaluation pipeline, and the held-out evaluation are not allowed to be modified by the agent throughout the calibration process. The agent can improve the controller, but cannot redefine the task or the criteria by which its performance is judged.

Rather than prescribing how the agent searches for improvements, \fw{} establishes a systematic protocol governing what the agent can modify, what remains fixed, how candidate controllers are evaluated, and when they are accepted. These rules are defined  before the search starts. Building on the separation between editable and frozen components introduced in autoresearch \citep{autoresearch}, \fw{} contributes the following:
\begin{itemize}
\item \emph{Controller- and task-agnostic agent-based calibration.}
\fw{} provides a general framework for calibrating controllers through LLM coding agents. %
\item \emph{Qualitative tuning from plain-language feedback.} Operators can iteratively shape closed-loop behaviour using plain-language descriptions of the desired changes, without directly specifying controller parameters or editing code.  The agent translates each statement into a modification of the controller configuration, while the frozen evaluation pipeline provides closed-loop experimental evidence on which the operator bases the acceptance decision and subsequent feedback. Importantly, hard constraints are enforced by the frozen pipeline, so that neither the agent nor the operator's statements can relax them. %

\item \emph{Quantitative tuning with a scalar metric.}
When a scalar design cost is available, \fw{} provides it to the agent as performance feedback, allowing the agent to propose successive modifications based on the measured results and the history of previous experiments.
Candidate acceptance is governed by a \emph{predefined} rule.

\item \emph{Search space for the agent.} The agent acts directly on the controller implementation and can modify components such as the reward or cost, the observation and action interfaces, and the architecture, independently of the underlying control method. The same protocol applies when the editable configuration is deliberately restricted to a set of bounded parameters.
\end{itemize}
We evaluate \fw{}  on three simulated case studies (see Fig.~\ref{fig:orca-scene}): 
\begin{itemize}
    \item[1.] \texttt{orca\_inhand}:  in-hand cube reorientation with a dexterous hand and a policy trained with reinforcement learning, for which a scalar selection metric is available. It is a \emph{quantitative} tuning case used also for a comparison with conventional parametric search.
    \item[2.] \texttt{carla\_overtake}: the tuning of a model predictive controller (MPC) and a path planner for overtaking in the CARLA driving simulator, in which a human operator specifies the desired driving style in plain English, interpreted by the agent. 
    \item[3.]  \texttt{nanodrone}:  the tuning of a neural controller for a multi-quadrotor crossing task with collision avoidance, in which candidates are selected based on a human operator's natural-language feedback.
\end{itemize}

The remainder of the paper is organized as follows. Section~\ref{sec:related} reviews the related work, and Section~\ref{sec:problem} formulates the controller configuration and tuning problem addressed in this paper. Section~\ref{sec:fw} introduces \fw{} and describes how it is  instantiated for  a given task. Section~\ref{sec:results} presents the case studies and their results. Finally, Section~\ref{sec:disc} summarizes the findings and discusses the limitations of the study.

\section{Related work}
\label{sec:related}

Coding agents have been evaluated on machine learning experimentation \citep{mlagentbench} and used to automate the cycle of scientific discovery from idea to paper \citep{aiscientist}. Closest to \fw{} in mechanism, \emph{autoresearch} \citep{autoresearch} lets an agent edit a single training script under a frozen evaluation and a fixed training budget, and keeps a change when one training run improves the validation metric; ASIA \citep{asia} applies an agentic loop to system identification. 
These loops optimize a scalar quantitative  metric that is fixed before the search starts, whereas \fw{} also supports qualitative tuning,  in which the operator conveys the desired behaviour in natural language during the search, as well as quantitative tuning, in which the agent uses a scalar design cost to guide its proposals.

\fw{} adopts the same separation between editable and frozen components as autoresearch and ASIA \citep{autoresearch,asia}, but it differs in its candidate selection protocol. %
When synthesis is stochastic, as  is the case for learned controllers, training the same configuration with two different random seeds can yield policies whose design costs differ substantially. A single training run therefore cannot tell whether an apparent improvement in design cost is due to the proposed modification or simply to variability across training seeds. In  \emph{quantitative} tuning, \fw{} evaluates each candidate using a fixed set of training seeds and accepts it only if its design cost improves by more than the estimated standard error of the incumbent (Section~\ref{sec:fw:quant-selection}). The final controller is evaluated on a separate held-out set after the search terminates. Conversely, when no scalar objective is available, candidate acceptance is delegated to a human operator, who inspects the evidence produced by the frozen evaluation pipeline. 

For learning-based controllers, the closest line of work is LLM-based reward design \citep{eureka,text2reward, hazra2025revolve}. Eureka \citep{eureka}, in particular, generates reward code with an LLM, selects candidates on a task fitness function distinct from the generated reward, refines them from training statistics and, optionally, textual human feedback. The method is demonstrated on dexterous in-hand manipulation. Similarly, AgenticRL automates the development and training of RL controllers for UAV navigation tasks, such as obstacle avoidance and landing, through iterative reward generation, policy evaluation, and refinement~\citep{khan2026agenticrl}. Its policy evaluation and behavioural diagnosis rely on task-specific performance metrics. REvolve \citep{hazra2025revolve} combines LLM-based reward design with evolutionary search, by using pairwise human preferences and natural-language feedback to guide the generation of the reward function. Pairwise preferences are converted into numerical fitness scores (Elo) that evaluate the fitness of candidate rewards. LLMs have also been used to design the observation and action models of RL agents \citep{loam2026} and to evolve the observation space on which rewards are built \citep{rosevolution2025}. 

These methods generally focus on individual design components while keeping the rest of the learning setup fixed. \fw{}, in contrast, allows multiple components of the controller configuration to be modified within the same tuning campaign. On \texttt{orca\_inhand} (Section~\ref{sec:results:hitl}),  for example, the modifications accepted in the human-in-the-loop campaign concern the action interface and the information available to the policy, rather than the reward. Moreover, in its qualitative tuning mode, unlike REvolve, \fw{}  allows  human feedback to guide candidate acceptance directly, without converting preferences into a scalar fitness score, and can be applied to scenarios beyond reward function generation and refinement.

Beyond individual design components, collaborating LLM agents have been used to automatically design and refine the training process of multi-agent reinforcement learning (MARL) systems, reducing the need for manual intervention in reward design and training configuration~\citep{lou2026agentstrainer}. In multi-robot systems, LLMs have also been used to generate and deploy executable control policies for robot swarms, with simulation-based evaluation and optional human feedback, across several tasks, including crossing with collision avoidance~\citep{ji2026genswarm}.
LLM agents have also been applied to classical control design: they iterate on PID and loop-shaping designs against time- and frequency-domain specifications \citep{controlagent}, generate controller structures and code from language requirements and tune their parameters in closed loop \citep{aics2026}, or generate a complete process-control pipeline whose parameters are then tuned via Bayesian optimization \citep{processctrl2026}.

These works demonstrate the application of LLM agents to both learning-based and classical control, but generally focus on specific aspects of the design process, such as training configuration, policy generation, or controller synthesis against predefined specifications. \fw{} instead provides a common framework for iteratively configuring controllers across different control paradigms, with candidate selection based either on a scalar design cost or on qualitative feedback from a human operator.

Among non-agentic approaches, \emph{preference-based} optimization is the closest counterpart to \fw{}'s  qualitative candidate-selection mechanism,
as it replaces a predefined closed-loop scalar objective with preferences expressed by a human operator between pairs of candidate configurations~\citep{bemporad2021glisp}, and has been applied to controller calibration \citep{zhu2022cglisp}. In a similar vein, LILO \citep{kobalczyk2026lilo} incorporates natural-language feedback into Bayesian optimization. %
An LLM is used solely to infer pairwise preferences, which Bayesian optimization then uses to learn a surrogate utility function and select candidates.
In both approaches, the candidates are proposed by a surrogate model over a parameter vector declared before the search starts. 
\fw{} differs in that candidates are  generated by a coding agent that directly modifies the controller configuration, while 
the human operator (in the \texttt{carla\_overtake} and \texttt{nanodrone} case studies) provides feedback based on the closed-loop experimental evidence. In particular, the operator can provide free-form feedback on paired candidate-incumbent evidence, guiding subsequent modifications rather than being restricted to providing preference signals to an optimization model.

\section{Problem formulation}

\label{sec:problem}

We consider the problem of tuning a controller for a given task. The formulation is agnostic to the underlying solution mechanism and therefore applies to conventional feedback controllers, online optimization-based controllers, and learned policies.

Let $\tau \in \mathcal{T}$ denote a task specification, including the plant or environment, task objectives,  and performance evaluation protocol. Let $a \in \mathcal{A}$ denote a solution method (\emph{i.e.}, the class of controller and the procedure that synthesizes it, such as a policy trained with proximal policy optimization (PPO)~\citep{ppo}, an MPC solved with sequential least-squares quadratic programming (SLSQP), or a neural controller trained via gradient-based optimization).  
The task $\tau$ and the method $a$ remain fixed throughout a campaign; what changes is the configuration $\theta \in \Theta_a$ of the method (\emph{e.g.}, the parameters of an MPC), where the configuration space $\Theta_a$ depends on $a$.
Depending on the method, $\theta$ may contain continuous, discrete, or categorical variables, including numerical controller parameters, algorithmic hyperparameters, or controller parameterization  choices.
We allow $\theta$ to represent a structured controller configuration which may include parameter values together with the objective or reward formulation, observation and action interfaces, or a neural network architecture parameterizing a controller. %
This generalization distinguishes the configuration problem considered in this work from conventional hyperparameter optimization, which requires a finite-dimensional search space to be defined a priori. 

Given a task $\tau$, solution method $a$, and configuration $\theta$, a synthesis operator $\synth(\cdot)$ produces a controller or policy,
\begin{equation}
\pi_{a,\theta}^{\tau}
=
\synth(a,\tau,\theta;\omega),
\label{eq:synthesis}
\end{equation}
where $\omega$ denotes stochasticity associated with controller synthesis, such as initialization or stochastic optimization. 
For a fixed-parameter controller like an MPC, $\synth$ may simply instantiate the controller from its configured parameters, whereas for a PPO policy, it includes the training procedure, whose outcome may vary with the random seed, e.g., due to network initialization and sampled training episodes.

\subsection{Qualitative tuning problem}

In qualitative tuning, the desired closed-loop behaviour is decided by a human operator rather than through  a predefined  cost function. At iteration $k$, the frozen evaluation pipeline of \fw{} provides evidence $\mathcal{E}(\theta_k)$ of the closed-loop behaviour 
resulting from the current configuration $\theta_k$,  for example, in the form of trajectories, statistics of a set of measurable metrics, or  rendered videos from a high-fidelity simulator.  After inspecting this evidence, a human operator provides a natural-language statement $\ell_k$. %
The statement  describes the desired change in behaviour (\emph{e.g.}, ``drive faster'', ``drone does not settle at its target'') based on the observed performance. The LLM agent maps the statement $\ell_k$, the incumbent $\theta_k$, and the experiment record $\mathcal{R}_k$ of the previous iterations to a candidate configuration,
\begin{equation}
\theta_c=\mathcal{G}\big(\ell_k,\theta_k,\mathcal{R}_k\big),
\label{eq:agent}
\end{equation}
which is synthesized according to~\eqref{eq:synthesis} and evaluated by the frozen pipeline. 
Qualitative tuning then consists in finding a feasible configuration that the operator judges at least as good as every incumbent configuration evaluated during the campaign. 
It is an iterative human-guided selection process, in which the incumbent at iteration $k+1$ is chosen as
\begin{align}
\label{eq:qual_selection}
    \theta_{k+1} =   \begin{cases} 
        \theta_{c}, & \text{if the operator accepts the candidate,} \\
        \theta_{k}, & \text{otherwise.}
    \end{cases} \quad \text{subject to} \ \mathbf{c}(a,\tau,\theta_{k+1})\leq\mathbf{0}
\end{align}
where $\mathbf{c}(\cdot)$ denotes hard constraints, such as safety, real-time, or computational resource limits, and the number of iterations  is typically chosen by the operator, who ends the campaign when the behaviour is satisfactory. The hard constraints are evaluated by the frozen pipeline and can be neither relaxed by the statements of the operator nor modified by the agent. %

\subsection{Quantitative tuning problem}
 
Quantitative tuning considers the setting in which the desired closed-loop performance can be specified before the search starts through a scalar evaluation metric.
Let $\mathcal{D}(\tau)$ denote the distribution of task instances prescribed by the evaluation protocol, where an instance $s$ fixes the random conditions of one closed-loop episode, such as the initial state, the reference signals, and any disturbance sequence. When a scalar evaluation metric $J$ is available, the cost incurred by a synthesized solution on an instance $s\sim\mathcal{D}(\tau)$ is $J\!\left(\pi_{a,\theta}^{\tau},s\right)$.
The expected cost is therefore
\begin{equation}
V(a,\tau,\theta)
=
\mathbb{E}_{\omega,\,s\sim\mathcal{D}(\tau)}
\left[
J\!\left(
\synth(a,\tau,\theta;\omega),s
\right)
\right],
\label{eq:problem}
\end{equation}
where the expectation is taken over the synthesis $\omega$ and the task instance $s$. In the \texttt{orca\_inhand} case study, for example, $\omega$ is the training seed, which determines the initialization of the policy network, the episodes sampled during training, and the observation noise injected during training, whereas $s$ comprises the random offsets of the initial joint positions of the hand, the initial position and yaw of the cube, and the sequence of target yaw angles. Since $V$  cannot generally be computed exactly, it is estimated empirically using a fixed \emph{design set} $\valset{}(\tau)$ of instances drawn from $\mathcal{D}(\tau)$ and, when synthesis is stochastic, multiple realizations of the synthesis procedure. The final configuration is evaluated separately on a held-out set drawn from the same distribution, which is not used during tuning.

For a fixed task \( \tau \) and solution method  \( a \), the \emph{quantitative} tuning problem is formulated as
\begin{equation}
\theta^*
\in
\arg\min_{\theta\in\Theta_a}
V(a,\tau,\theta)
\quad
\text{s.t.}
\quad
\mathbf{c}(a,\tau,\theta)\leq\mathbf{0},
\label{eq:config}
\end{equation}
where $\mathbf{c}(\cdot)$ collects hard constraints, such as safety, real-time, or computational resource limits. As in qualitative tuning, feasibility is treated separately from task performance, \emph{i.e.}, a configuration violating a hard constraint is not considered a valid solution regardless of its measured task cost. The formulation in \eqref{eq:config} encompasses both conventional parametric tuning and structured controller configuration, in the scalar-objective case. The distinction lies not in the  objective, but in how $\Theta_a$ is represented and explored.

The proposed \fw{} framework, described in the next section, addresses both quantitative and qualitative tuning problems. The case study in Section~\ref{sec:case:orca-inhand} illustrates quantitative tuning, whereas the case studies in Sections~\ref{sec:results_carla} and~\ref{sec:results:nanodrone} illustrate qualitative tuning, in which the desired behaviour is conveyed through feedback from a human operator. 

\section{\fw: an agentic framework for controller tuning}
\label{sec:fw}
\label{sec:fw:protocol}

The  \fw{} framework establishes a protocol for iteratively configuring controllers while keeping the task specification, evaluation pipeline, hard constraints, and held-out evaluation outside the agent's control. Before a campaign starts, the editable components, computational budget, selection rules, and roles of the agent and human operator are specified. In qualitative campaigns, the budget may instead be determined by the operator, who ends the campaign when the desired closed-loop behaviour is achieved.

The editable configuration determines which components of the controller the agent may modify. Depending on the application, these may range from numerical parameters to structural components such as  reward functions, observation and action interfaces, and network architectures.  The framework does not prescribe how the agent searches for improvements; rather, it defines how candidate configurations are evaluated and selected,  ensuring that the frozen components remain outside the agent's control.

The following subsections describe the iterative search procedure and the candidate-selection protocols for quantitative and qualitative tuning.

\subsection{Iterative search}

\label{sec:fw:loop}

\begin{figure}[t]
\centering

\begin{tikzpicture}[
  font=\small,
  box/.style={
    draw=black!55, rounded corners=2pt, align=center, fill=white,
    inner sep=3pt, text width=22mm, minimum height=10mm
  },
  state/.style={box, draw=stateln, fill=statebg},
  frozenbox/.style={box, draw=iceln, fill=icebg},
  arr/.style={-{Latex[length=2mm,width=1.6mm]}, semithick, draw=black!70},
  lbl/.style={font=\footnotesize, inner sep=2pt}
]

\node[state] (inc)    at (0,0)      {Incumbent $\theta_k$};
\node[box]   (agent)  at (3.9,0)    {Agent};
\node[box]   (synth)  at (7.8,0)    {Synthesis};
\node[state] (rec)    at (3.9,-1.6) {Experiment record};

\node[frozenbox] (sel) at (3.9,-3.6) {Selection};
\node[frozenbox] (val) at (7.8,-3.6) {Evaluation};

\begin{scope}[on background layer]
  \node[draw=iceln, dashed, rounded corners=3pt,
        inner xsep=3.5mm, inner ysep=6mm,
        fit=(val)(sel)] (frozen) {};
\end{scope}
\pic[draw=iceln, thick] at ($(frozen.north east)+(-4mm,-4mm)$) {snowflake};

\draw[arr] (inc)   -- (agent);
\draw[arr] (agent) -- node[lbl, above] {$\theta_c$} (synth);
\draw[arr] (synth) -- node[lbl, right] {$\pi_{a,\theta_c}^{\tau}$} (val);
\draw[arr] (val)   -- node[lbl, above, align=center]
                       {$\widehat{V}(\theta_c)$,\\ $\mathbf{c}(\theta_c)$} (sel);
\draw[arr] (sel)   -- (rec);
\draw[arr] (rec)   -- (agent);
\draw[arr, draw=stateln] (sel.west) -| node[lbl, pos=0.25, above] {\texttt{keep}} (inc.south);

\node[box, draw=black, text=black] (op) at (3.9,1.6) {Human operator};
\draw[arr, draw=black] (op) -- node[lbl, right, text=black] {$\ell_k$} (agent);
\draw[arr, draw=black] (val.east) -- ++(0.7,0) |- node[lbl, pos=0.75, above, text=black] {evidence $\mathcal{E}(\theta_c)$} (op.east);

\end{tikzpicture}
\caption{The \fw{} search loop. The agent proposes a candidate
$\theta_c$ from the incumbent and the experiment record; the candidate is
synthesized and measured by the evaluation pipeline, which is frozen for the
duration of the campaign (\snowflakesym). %
Only a candidate classified as
\texttt{keep} replaces the incumbent, while every outcome is appended to the record. In quantitative tuning campaigns, selection is based on the design cost $\widehat{V}$ and the constraint values $\mathbf{c}$.
In qualitative campaigns, the operator inspects the evidence $\mathcal{E}(\theta_c)$ produced by the frozen pipeline and returns a statement $\ell_k$ in natural language, which conveys  the feedback about the candidate;  the judgment of the operator takes the place of the comparison of design costs.}
\label{fig:loop}
\end{figure}
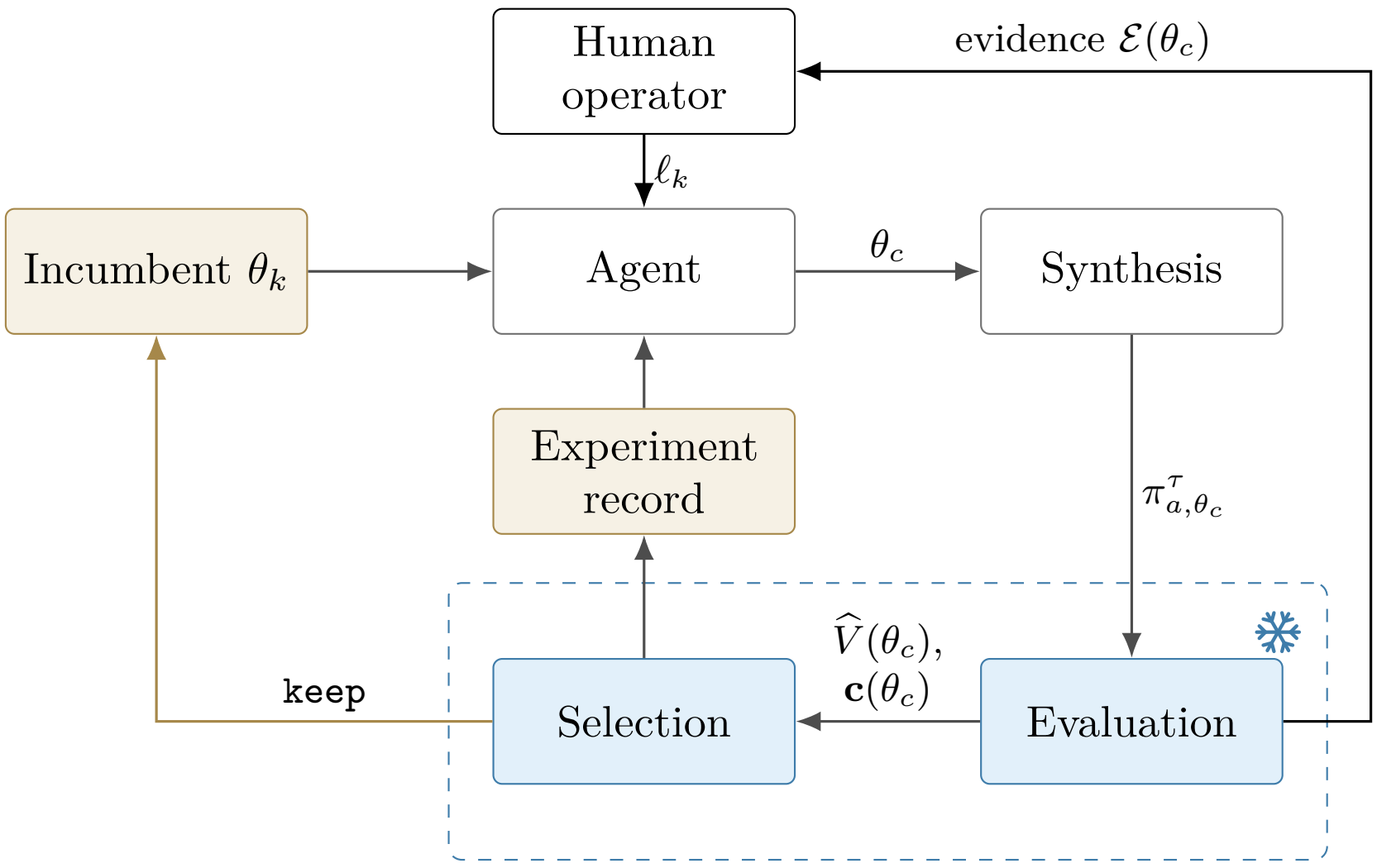

Figure~\ref{fig:loop} illustrates the \fw{} search loop.
At each iteration $k$, the agent uses the current incumbent $\theta_k$, the available feedback $\ell_k$, and the experiment record to propose a candidate configuration $\theta_c$.  
The candidate is then synthesized according to \eqref{eq:synthesis}, the closed-loop experiment is performed  and performance is  evaluated using the frozen evaluation pipeline. %
A candidate accepted by the human operator or via the design cost becomes the new incumbent, whereas all other candidates are discarded as a basis for subsequent modifications, although their evaluation results remain available in the experiment record. The search therefore produces, over $K$ iterations, a sequence $\theta_0,\theta_1,\ldots,\theta_K$ of incumbent configurations, starting from the initial configuration $\theta_0$, where $\theta_{k+1}=\theta_c$ if the candidate is accepted, and $\theta_{k+1}=\theta_k$ otherwise.

Each iteration records the candidate implementation, the measured evaluation results, the statement of the human operator and the rationale for the proposed modification. This record is provided to the agent at subsequent iterations and constitutes an auditable trace of the search, from the initial configuration to the final one.

\subsection{Candidate selection}\label{sec:setup:selection}

Each candidate is evaluated against the current incumbent according to a selection protocol defined before the search starts, which classifies it as \texttt{keep}, \texttt{tie}, or \texttt{discard}. A candidate classified as \texttt{keep}  replaces the incumbent. A candidate classified as \texttt{discard} is judged worse than the incumbent, or violates a hard constraint, and is rejected. Optionally, the protocol may include a third outcome, \texttt{tie}, for a candidate judged neither better nor worse: the incumbent is retained, and the outcome is logged in the experiment record, from which the agent draws when proposing subsequent candidates. Only a \texttt{keep} therefore changes the incumbent. In quantitative campaigns the outcome is computed by the rule of Section~\ref{sec:fw:quant-selection}; in qualitative campaigns it is the judgment of the operator (Section~\ref{sec:fw:qual-selection}). The evaluation pipeline computes the cost $J$, or the evidence presented to the operator, from measured closed-loop behaviour, independently of any objective or reward internal to the controller. Modifying such a quantity may change the synthesized controller, but not the quantity used to select it. For the same reason, the held-out evaluation is kept separate from selection and is run only after the search terminates.
\subsubsection{Selection protocol in quantitative tuning}
\label{sec:fw:quant-selection}
The objective $V$ in Eq.~\eqref{eq:problem} is estimated empirically. For a configuration evaluated over $r$ independent realizations and a fixed design set $\valset{}$ containing $N$ instances, the empirical cost of realization $i$ is
\begin{equation}
\widehat{J}_i(\theta)
=
\frac{1}{N}
\sum_{s\in\valset{}}
J\!\left(
\synth(a,\tau,\theta;\omega_i),s
\right),
\end{equation}
with the sample mean $\widehat{V}(\theta)$, hereafter the \emph{design cost}, and sample standard deviation $\widehat{\sigma}(\theta)$ over the $r$ realizations defined by
\begin{equation}
\widehat{V}(\theta)
=
\frac{1}{r}\sum_{i=1}^{r}\widehat{J}_i(\theta),
\qquad
\widehat{\sigma}(\theta)
=
\sqrt{\frac{1}{r-1}\sum_{i=1}^{r}\left(\widehat{J}_i(\theta)-\widehat{V}(\theta)\right)^2}.
\label{eq:vbar}
\end{equation}
The standard error of the sample mean $\widehat{V}(\theta)$ is then estimated as
\begin{equation}
\operatorname{se}(\theta)
=
\frac{\widehat{\sigma}(\theta)}{\sqrt{r}}.
\end{equation}
For deterministic synthesis, $r=1$ and variability is characterized through the design instances. For stochastic synthesis, such as the training of learned controllers, the $r$ realizations correspond to a fixed set of seeds, identical for all candidates within a campaign.
A candidate violating any hard constraint is discarded. A feasible candidate $\theta_c$ is classified against the incumbent $\theta_k$ %
according to
\begin{equation}
\begin{cases}
\texttt{keep}
& \text{if } \widehat{V}(\theta_c)
< \widehat{V}(\theta_{k})-\operatorname{se}(\theta_{k}),\\[2pt]
\texttt{tie}
& \text{if } \left|\widehat{V}(\theta_c)-\widehat{V}(\theta_{k})\right|
\leq \operatorname{se}(\theta_{k}),\\[2pt]
\texttt{discard}
& \text{otherwise}.
\end{cases}
\label{eq:decision}
\end{equation}

A tied candidate leaves the incumbent unchanged. The tie band is a protocol-level tolerance to measured evaluation variability rather than a statistical hypothesis test. %

\subsubsection{Selection in qualitative campaigns}
\label{sec:fw:qual-selection}
In qualitative campaigns, hard constraints are checked automatically before a candidate is presented to the operator. Any candidate violating a hard constraint is discarded, and the incumbent configuration is restored, regardless of the operator's feedback. For a feasible candidate, the operator compares its closed-loop behaviour with that of the incumbent using evidence generated on the same design instances. The operator then provides feedback indicating whether the modification improved the desired behaviour and how the tuning should proceed. This feedback and the corresponding selection decision are recorded in the experiment record. The decision takes one of three outcomes: \texttt{keep}, \texttt{tie}, or \texttt{discard}.%

\subsection{\fw{} Framework instantiation}

\label{sec:setup:instantiation}

The \texttt{README.md} file of the public \fw{} repository on GitHub\footnote{\repolink{https://github.com/my-rice/acta-agentic-control}} is the reference guide for instantiating the framework on a new task. It gives the step-by-step procedure to set up and run a campaign, and this subsection only summarizes how that procedure was applied to the three case studies considered in this work. %

Table~\ref{tab:files} summarizes how the frozen/editable partition is implemented at the file level in each task repository. 
On \texttt{orca\_inhand}, for instance, a single frozen module defines the scene, the goal generator, the training budget, and the scorer of Eq.~\eqref{eq:orca-metric}, while the observations, rewards, and action interface, and the PPO configuration, are defined in two editable modules. The experiment record consists of a tab-separated results table and a free-text search journal, both committed together with each candidate. On \texttt{carla\_overtake}, the agent proposes updates to 21 predefined parameters of the path planner and MPC. %
These proposals are validated against their prescribed bounds and, if valid, written by the driver script to the two corresponding parameter files.  The experiment record additionally contains the memory table passed to the agent at every iteration. On \texttt{nanodrone}, the agent edits only one configuration file, which exposes the loss, recurrent equilibrium network (REN), and training hyperparameters that are allowed to be changed during the campaign, while the implementation and evaluation code remain frozen. The experiment record additionally preserves paired-evidence reports, operator feedback, the agent's interpretations, and the resulting decisions on the candidate.

The complete campaign protocol is written in a protocol document stored in the task repository. A campaign is then initiated with the task-independent prompt shown in Fig.~\ref{fig:prompt}, in which only the bracketed placeholders are instantiated for each case study. The prompt carries no task-specific information, so that every protocol detail is recorded in the versioned protocol document rather than conveyed through the interaction with the agent.
The prohibition on automated experiment loops requires the agent to initiate each candidate evaluation as a separate run. This ensures that the results of each candidate are recorded individually and that the prescribed evaluation and selection process is completed before the next candidate is proposed.

\begin{figure}[t]
\centering
\fbox{\parbox{0.94\linewidth}{\small\raggedright
Read \textit{$\langle$protocol document$\rangle$} and start a new experiment cycle, following its loop exactly. Do the setup first. Then, at each iteration, use the available feedback and experiment record to  apply one experimental change to \textit{$\langle$editable components$\rangle$}, run the tests, inspect the evaluation results and evidence, commit the change, store the iteration artefacts in \textit{$\langle$artefact directory$\rangle$}, log the result to \textit{$\langle$results table$\rangle$} and \textit{$\langle$search journal$\rangle$}, and apply the prescribed selection protocol, including hard-constraint checks and any required operator judgment, to then keep, tie, or discard the candidate. Stop when the prescribed stopping condition is met, then run \textit{$\langle$held-out evaluation$\rangle$} once on the final incumbent. Keep commentary minimal and do not create any loop script: \textit{$\langle$run driver$\rangle$} must remain a single-run driver.
}}
\caption{Task-independent prompt used to initiate an \fw{} campaign. Bracketed placeholders are instantiated per case study; all remaining protocol details are specified in the protocol document.}
\label{fig:prompt}
\end{figure}

\begin{table}[t!]
\centering
\footnotesize
\setlength{\tabcolsep}{4pt}
\begin{tabular}{@{}lll@{}}
\toprule
Component & Role & Status \\
\midrule
Task specification & plant, task, fixed constants, evaluation conditions & Frozen \\
Evaluation pipeline & candidate scoring and feasibility checks & Frozen \\
Held-out pipeline & final evaluation and reporting & Frozen \\
Controller/policy & control law, reward/cost, observations, actions & Editable \\
Training procedure & optimizer and training hyperparameters & Editable$^{\dagger}$ \\
Experiment record & results, candidate history, search journal & Append-only \\
\bottomrule
\end{tabular}
\caption{Generic frozen/editable partition used to instantiate \fw{} across the case studies. $^{\dagger}$Applicable to case studies with learned controllers.}
\label{tab:files}
\end{table}

\section{Case studies and results}
\label{sec:results}
\label{sec:setup}

\fw{} is evaluated on three simulated control case studies, summarized in Table~\ref{tab:case-studies} and shown in Fig.~\ref{fig:orca-scene}. They cover the quantitative case (\texttt{orca\_inhand}) and two qualitative campaigns, in which the objective is conveyed in plain language by a driver (\texttt{carla\_overtake}) or by an operator who inspects paired evidence (\texttt{nanodrone}). On each of them, the framework is instantiated as described in Section~\ref{sec:setup:instantiation}. Sections~\ref{sec:case:orca-inhand}--\ref{sec:results:nanodrone} present each case study together with its results, while additional  implementation details are given in Appendix~\ref{app:cases}.

\begin{table}[t]
\centering
\footnotesize
\setlength{\tabcolsep}{4pt}
\begin{tabular}{@{}l>{\centering\arraybackslash}p{0.3\linewidth}*{2}{>{\centering\arraybackslash}p{0.2\linewidth}}@{}}
\toprule
 & \texttt{orca\_inhand} & \texttt{carla\_overtake} & \texttt{nanodrone} \\
\midrule
Controller to be configured & PPO \citep{ppo} & MPC and path planner~\citep{paden2016survey} 
& Performance-boosting REN \citep{furieri2024learning} \\
Plant & Orcahand v2, 17 DoF + free cube & Passenger car in CARLA & Four Crazyflie 2.0 quadrotors \\
Task & In-hand cube yaw reorientation & Overtaking slow cars by lane change & Two-way crossing with collision avoidance \\
Metric & \texttt{reorient\_score} & Human feedback in plain English & Human feedback from paired evidence \\
ACTA Tuning mode & Quantitative (autonomous and human-in-the-loop) & Qualitative & Qualitative \\
Agent edits & Observations, reward, action interface, network, PPO hyperparameters & Path planner and MPC parameters & Loss weights, gains, REN sizes, training hyperparameters \\
\bottomrule
\end{tabular}
\caption{Case studies used to evaluate \fw{}.
}
\label{tab:case-studies}
\end{table}

\subsection{In-hand cube reorientation with a dexterous hand (\texttt{orca\_inhand})}
\label{sec:case:orca-inhand}

This case study validates \fw{} in the quantitative setting, on a learned controller whose closed-loop cost varies substantially across training seeds. \fw{} is run both autonomously and with a human in the loop. As a reference, the autonomous campaign is compared with two parametric search methods given a larger training budget (Section~\ref{sec:results:headtohead}), while the human-in-the-loop campaign is reported in Section~\ref{sec:results:hitl}.

The plant is the right Orcahand v2 \citep{orcahand}, a fixed-base anthropomorphic hand with $17$ actuated joints, simulated in MuJoCo \citep{todorov2012mujoco} through the mjlab framework \citep{mjlab} with contacts enabled. The hand is mounted palm-up and holds a free rigid cube in its fingers (Fig.~\ref{fig:orca-scene}, left). A PPO \citep{ppo} policy outputs joint-position offsets with respect to a fixed grasp posture at $50$\,Hz, and the task is to rotate the cube about the palm normal to a sequence of target yaw angles without dropping it. The candidates are selected based on a scalar cost, \texttt{reorient\_score}, measured in closed loop and independent of the reward used for training. It combines three terms: the first measures how closely the cube follows the target yaw, the second penalizes dropping the cube, and the third penalizes chattering of the actions (Eq.~\eqref{eq:orca-metric} in Appendix~\ref{app:orca}).

Candidates are scored on a design batch of $1024$ episodes, and the final configuration on a held-out batch of $2048$ episodes, evaluated only once after the search terminates. Since PPO training on this contact-rich task is highly variable, each candidate is trained with $r=3$ fixed seeds for $400$ PPO iterations, and $\widehat{V}$ is the mean cost over the three resulting policies. Only the components that define the task and its evaluation are frozen, namely the hand and cube models, the goal generator, the training budget, and the scorer. Everything that defines the controller and its training may be modified by the agent, from the observations, the reward, and the action interface to the network architecture and the PPO hyperparameters. The episode protocol, the initial configuration, and the baseline measurements are detailed in Appendix~\ref{app:orca}.

\label{sec:setup:hitl}
The \texttt{orca\_inhand} case study is run in two modes. In \emph{human-in-the-loop} mode, the prompt of Fig.~\ref{fig:prompt} is extended with the instruction to stop after each iteration, at which point the agent presents to a human operator the current incumbent, its metrics on the design batch, a rendered rollout, a short description of the observed behaviour, and a proposed next modification. The operator may confirm the proposal, replace it, or give high-level directions that the agent translates into the next single modification, and may in principle override Eq.~\eqref{eq:decision}. In the campaign reported here, the feedback ranges from approving the proposal to naming the component to modify and, occasionally, its new value, and every classification follows Eq.~\eqref{eq:decision}.

In \emph{autonomous} mode, the operator step is replaced by a written report, produced by the agent at the end of every iteration, that identifies the current bottleneck among the metric components, describes the rendered behaviour, and argues for the next modification. The autonomous protocol is otherwise identical to the human-in-the-loop one: both campaigns start from the same commit, with byte-identical task, controller, and training files, and share the selection metric, the training seeds and budget, and the decision rule. Both campaigns comprise $21$ iterations (the baseline and $20$ candidates), that is, $63$ training runs. The operator closed the human-in-the-loop campaign after $21$ iterations, and the autonomous budget was fixed in advance to the same length, so that the two modes are compared at equal compute.

\subsubsection{Comparison with parametric search}
\label{sec:results:headtohead}
\label{sec:results:traces}
\label{sec:results:bias}

A parametric search requires the parameters to be tuned, and their ranges to be specified before the search starts. For the baselines, a six-dimensional space $\Theta_{\mathrm{par}}\subset\Theta_{\mathrm{agent}}$ was therefore declared before either of them was run, covering the main reward weights and kernel widths and the PPO target KL divergence (Appendix~\ref{app:orca:param}). Two samplers explore this space: uniform random search \citep{randomsearch}, and the tree-structured Parzen estimator (TPE) \citep{tpe}, as implemented in Optuna \citep{optuna}. Their candidates are scored with the same frozen pipeline as those of \fw{}. Each sampler is given $60$ candidates ($180$ training runs), about three times the budget of an agentic campaign. The larger budget favours the baselines and is needed for TPE to be meaningful: TPE starts from $10$ random trials, and with only $20$ candidates in six dimensions, it would be practically indistinguishable from random search.

\begin{figure}[t]
\centering
\includegraphics[width=0.7\linewidth]{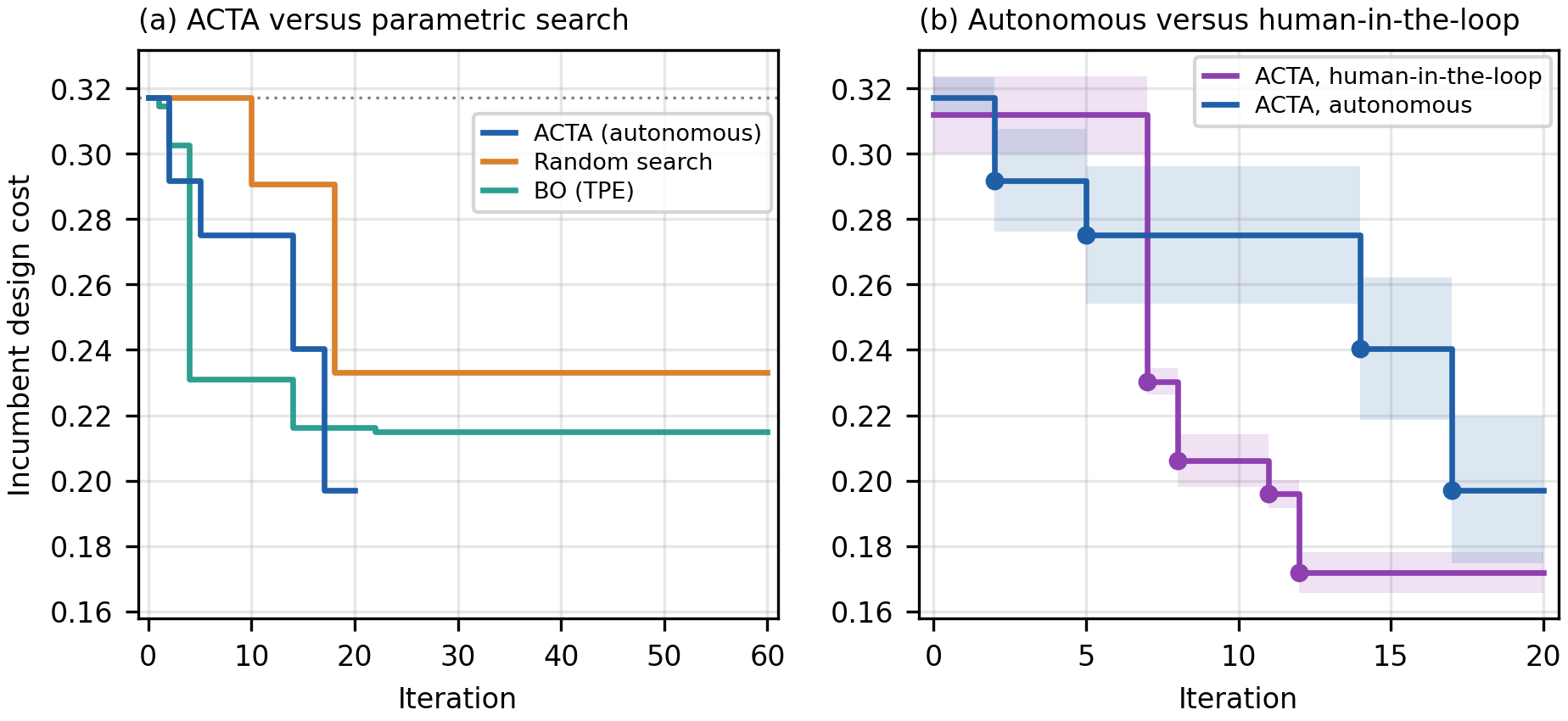}
\caption{Incumbent three-seed design cost against iteration on \texttt{orca\_inhand}. (a) \fw{}, run in autonomous mode, versus parametric search; the dotted line is the cost of the untuned baseline, which is the initial incumbent of every arm. (b) Autonomous versus human-in-the-loop operation at equal compute ($63$ training runs each), with the standard error over the three training seeds shaded; markers are the kept candidates.}
\label{fig:orca-traces}
\end{figure}

Figure~\ref{fig:orca-traces}a and Table~\ref{tab:results} summarize the comparison, with \fw{} run in autonomous mode. On the three-seed design cost $\widehat{V}$, on which every arm selected, \fw{} reaches $0.197$, against $0.215$ for TPE and $0.233$ for random search, with one third of their training runs. A configuration, however, is deployed as a single trained policy rather than as a three-seed mean. For each arm, the policy trained with the first seed (seed A) under the final configuration was therefore also evaluated on the held-out batch, where \fw{} scores $0.177$, against $0.271$ for random search and $0.305$ for TPE. \fw{} thus ranks first on both measurements. %

\begin{table}[t]
\centering
\footnotesize
\begin{tabular}{@{}lccc@{}}
\toprule
 & \fw{} & Random & BO (TPE) \\
\midrule
Design, three seeds & $\mathbf{0.197}\pm0.022$ & $0.233\pm0.034$ & $0.215\pm0.035$ \\
Design, seed A & $\mathbf{0.174}$ & $0.269$ & $0.285$ \\
Held-out, seed A & $\mathbf{0.177}$ & $0.271$ & $0.305$ \\
\midrule
Training runs & $63$ & $180$ & $180$ \\
\bottomrule
\end{tabular}
\caption{\texttt{reorient\_score} of the final configuration of \fw{}, run in autonomous mode, and of the parametric baselines on \texttt{orca\_inhand} (lower is better). The first row is the three-seed design cost $\widehat{V}\pm\operatorname{se}$, on which every arm selected; the next two rows score the checkpoint shipped by each arm, namely the policy trained with the first training seed (seed A) under the final configuration, on the design and held-out batches. The last row gives the number of training runs consumed by the search.}
\label{tab:results}
\end{table}

The shipped checkpoints of the samplers are markedly worse than the three-seed mean on which they were selected, whereas  \fw{} shows no such degradation (Table~\ref{tab:results}). This is the expected effect of selecting the minimum over many noisy estimates: the more candidates are screened, the more likely it is that the selected one benefited from favourable seeds. \fw{} screens fewer candidates and accepts one only if it improves on the incumbent by more than one standard error, which limits, but does not remove, this effect. %

\begin{figure}[t]
\centering
\includegraphics[width=0.7\linewidth]{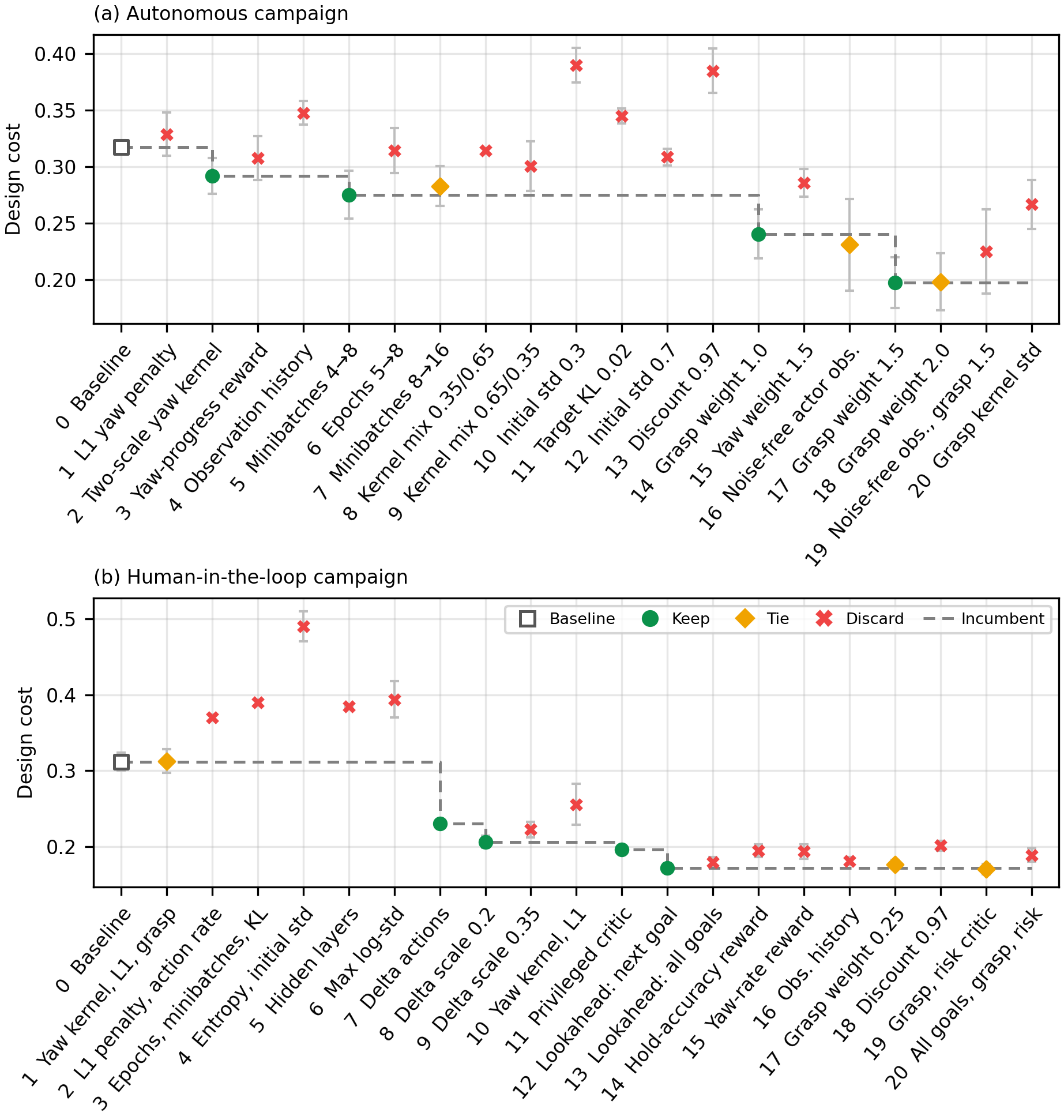}
\caption{Search traces of (a) the autonomous and (b) the human-in-the-loop campaign on \texttt{orca\_inhand}. Each marker is the design cost $\widehat{V}$ of one candidate (mean $\pm$ standard error over three training seeds), classified by Eq.~\eqref{eq:decision} as \texttt{keep}, \texttt{tie}, or \texttt{discard}; the dashed line is the incumbent. Labels give the modification introduced at each iteration.}
\label{fig:orca-progress}
\end{figure}

Every candidate of the two agentic campaigns is plotted in Fig.~\ref{fig:orca-progress} with the standard error over its three training seeds and labelled with the modification it introduced, so that the figures also summarize the experiment record. In the autonomous campaign (Fig.~\ref{fig:orca-progress}a), $4$ of the $20$ candidates are kept, $3$ are tied, and $13$ are discarded. All four kept modifications act on the reward or on the PPO hyperparameters, two of them within $\Theta_{\mathrm{par}}$, so the advantage of \fw{} in this campaign does not come from a larger search space but from how the next candidate is chosen. The samplers draw each candidate from a distribution over $\Theta_{\mathrm{par}}$, which TPE adapts to the costs observed so far. The agent, instead, decomposes the cost into its terms, inspects the rendered behaviour, and formulates a hypothesis on the cause of the dominant term, which the next candidate tests. For instance, it attributed the residual yaw error to the single Gaussian reorientation kernel, which gives almost no reward for large errors, and replaced it with the sum of a coarse and a fine kernel; later, when drops accounted for a fifth of the cost, it doubled the weight of the grasp-keeping reward, which reduced the drop rate by $64\%$. These hypotheses rely on knowledge of reward design and reinforcement learning that the underlying model acquired during pretraining, and on the outcomes of earlier candidates in the experiment record. This explains how \fw{} can reach a lower cost than the samplers with fewer candidates, although this experiment does not show how much of the advantage comes from pretraining and how much from the experiment record.

This comparison is not between methods given identical information. The agent has access to the controller implementation, diagnostic measurements, the experiment record, and rendered behaviour, whereas the samplers receive only the scalar cost and search a strict subset of the configuration space of the agent. This asymmetry is part of the framework rather than a confound, and the results should be read as a comparison between complete search procedures. Moreover, each arm is a single search: \fw{} ranks first on every measurement, but with three seeds per configuration and a single held-out policy per arm, these data do not determine the size of its advantage.

\subsubsection{Human-in-the-loop operation}
\label{sec:results:hitl}

In the human-in-the-loop campaign (Fig.~\ref{fig:orca-progress}b), the same counts of $4$ kept, $3$ tied, and $13$ discarded candidates are obtained, and the design cost decreases from $0.312$ to $0.172$ ($-44.9\%$). The first six candidates, all of which modify the reward shape or the learning setup, yield one tie and five discards. The largest improvement occurs at iteration~7, where the action interface is changed from absolute joint-position offsets to increments that are integrated and clipped to the frozen offset range, with the integrator state added to the observations; together with the adjustment of the increment scale at iteration~8, this change accounts for approximately three quarters of the total improvement. The two remaining kept candidates give the critic privileged information that is withheld from the actor, namely the cube's linear velocity, the full goal schedule, and the episode phase (iteration~11), and give the actor a one-step lookahead consisting of the next target yaw and the normalized time until the goal switch (iteration~12).

Figure~\ref{fig:orca-traces}b compares the two campaigns at equal compute. On the design batch, the human-in-the-loop campaign ends $12.8\%$ lower than the autonomous one ($0.172$ against $0.197$), and its incumbent falls below the final autonomous value at iteration~11. All four human-in-the-loop \texttt{keeps} change the action interface or the information available to the actor and critic, none of which can be expressed within $\Theta_{\mathrm{par}}$, while two of the four autonomous \texttt{keeps} lie within it; the delta action interface, which produced most of the human-in-the-loop improvement, was introduced at the operator's request. On held-out data the order is reversed: the human-in-the-loop checkpoint scores $0.182$ on the design batch and $0.190$ on the held-out batch, against $0.174$ and $0.177$ for the autonomous one (Table~\ref{tab:results}). Each value is a single evaluation of a single checkpoint, so this experiment does not resolve the order of the two campaigns on held-out data; at equal budget, the two modes reach comparable held-out performance through different sequences of modifications.

\subsection{Qualitative tuning of an MPC for overtaking in CARLA (\texttt{carla\_overtake})}\label{sec:results_carla}

In this case study, the plant is a Lincoln MKZ passenger car in the CARLA simulator (version 0.9.16)~\citep{dosovitskiy2017carla}, run in synchronous mode with a control sampling time of $\Delta t=0.1$\,s, so that the simulated world does not advance while the controller computes its command (Fig.~\ref{fig:orca-scene}, middle). 

\begin{figure}[t]
\centering
\includegraphics[width=0.7\linewidth]{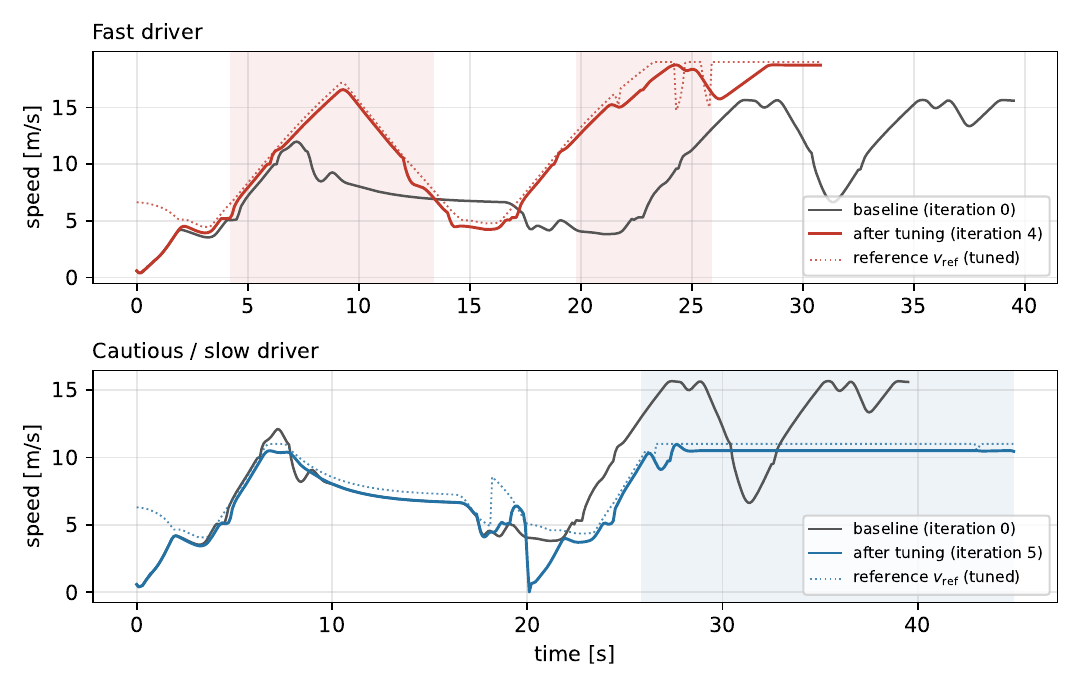}\\[4pt]
\includegraphics[width=0.7\linewidth]{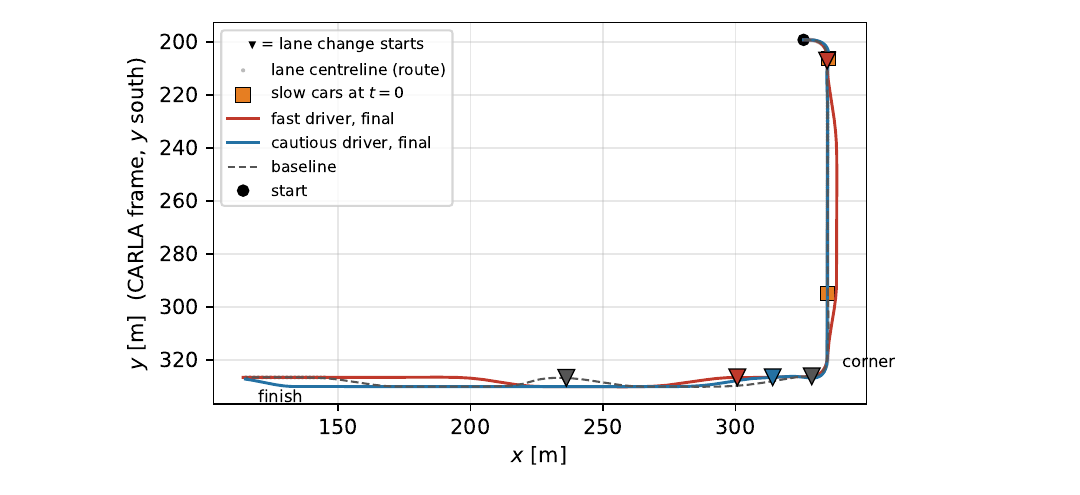}
\caption{Final metrics of the  \texttt{carla\_overtake} sessions against the baseline. Top (speed profiles during fast and slow driving): speed of the ego vehicle; shaded areas mark the lane-change and passing phases of the tuned runs, and dotted lines the speed reference of the planner. The first pass of the fast driver starts at $4$\,s instead of $22$\,s; the cautious driver holds $11$\,m/s and passes both vehicles in one manoeuvre on the straight road.  Bottom (route in Town01): trajectories on the tuning route in the CARLA frame; triangles mark the start of a lane change out of the ego lane.}
\label{fig:carla-traces}
\end{figure}

The task is to complete a  route in the Town01 map, consisting of three straight road segments and  two $90^\circ$ corners, while overtaking two slower vehicles, see Figure~\ref{fig:carla-traces}. The slower vehicles start about $13$\,m and $100$\,m ahead of the ego vehicle, follow their lane with target speeds of $7.1$ and $5.4$\,m/s, and slow down for the corner; the ego vehicle starts practically from rest. 
A pass consists of a lane change into the opposite lane, a phase alongside the slower vehicle, and a lane change back. How early to overtake, how much free road to require, how fast to drive, and how smoothly are matters of driving style rather than of correctness, which makes the task a natural testbed for \fw{} qualitative tuning.

The control strategy is a fixed two-layer stack consisting of a \emph{path planner}~\citep{paden2016survey} and an \emph{MPC} controller~\citep{rmd2017}. The editable configuration for the agent consists  of   $12$ parameters of the path planner and $9$ of the MPC, each with specified hard bounds.
The details of this case study are given in Appendix~\ref{app:carla_overtake}.

Two \fw{} sessions are run on \texttt{carla\_overtake}, both starting from the same baseline parameters (see Table~\ref{tab:carla-params} in Appendix~\ref{app:carla_overtake}). They involve a \emph{fast driver} and a \emph{cautious driver}, who give their feedback sentences after watching the CARLA video, one per iteration of \fw{}. The sentences are quoted verbatim in Table~\ref{tab:carla-iterations}, together with the interpretation of the agent and the parameters it changed. 
 All  candidates satisfied the hard constraints and are retained, so that the sequence of incumbents coincides with the sequence of candidates, $\theta_k = \theta_c$ for all iterations.

\begin{table}[t]
\centering
\footnotesize
\setlength{\tabcolsep}{3pt}
\begin{tabularx}{\linewidth}{@{}c>{\raggedright\arraybackslash}p{0.25\linewidth}>{\raggedright\arraybackslash}X>{\raggedright\arraybackslash}p{0.17\linewidth}rrrr@{}}
\toprule
It. & Feedback of the driver & Interpretation  of the agent & Parameters changed & Finish [s] &  $\bar v$ [m/s] & Jerk & TTC [s] \\
\midrule
\multicolumn{8}{@{}l}{\emph{Fast driver}} \\
0 & --- (baseline) & --- & --- & $39.5$ & $8.88$ & $3.53$ & $2.34$ \\
1 & \fb{I want to drive faster and get past these cars sooner.} & the corner gate blocked the first pass for 118 steps; relax it & $f_{\mathrm{zone}}$ $1.0\to0.87$ & $33.3$ & $10.54$ & $2.95$ & $3.58$ \\
2 & \fb{Still too slow behind the car ahead. Commit to the overtake earlier.} & start the lane change at a larger gap; relax the gate further & $d_{\mathrm{trig}}$ $18\to36$, $f_{\mathrm{zone}}$ $0.87\to0.80$ & $33.1$ & $10.59$ & $2.73$ & $4.03$ \\
3 & \fb{Faster on the straights please; I don't mind a firmer ride.} & raise the cruise speed and the speed-tracking weight & $v_c$ $16\to19$, $q_v$ $2000\to2800$ & $32.1$ & $10.97$ & $3.08$ & $3.89$ \\
4 & \fb{You may still increase speed, to reduce finish time.} & the corner cap, not the cruise speed, now limits the pace; raise the lateral preference & $a^{\max}_{\mathrm{lat}}$ $3.0\to3.6$ & $30.8$ & $11.41$ & $2.89$ & $3.78$ \\
\midrule
\multicolumn{8}{@{}l}{\emph{Cautious driver}} \\
0 & --- (baseline) & --- & --- & $39.5$ & $8.88$ & $3.55$ & $2.33$ \\
1 & \fb{Keep a bigger gap to the car in front before you decide to pass.} & hold a larger following gap; also shortened the return lane change, without explanation & $d_{\mathrm{safe}}$ $10\to13$, $L_{\mathrm{ret}}$ $32\to24$, $d_{\mathrm{trig}}$ $18\to19.5^{\ast}$ & $40.8$ & $8.61$ & $3.31$ & $2.15$ \\
2 & \fb{Only overtake when there is plenty of room; otherwise just follow.} & require a longer free straight before a pass & $f_{\mathrm{zone}}$ $1.0\to1.3$ & $41.1$ & $8.55$ & $3.32$ & $2.15$ \\
3 & \fb{Return to my lane only when you are well clear of the car you passed.} & stay longer in the passing lane before returning & $d_{\mathrm{pass}}$ $10\to14$ & $38.2$ & $9.18$ & $2.77$ & $4.04$ \\
4 & \fb{drive slow, you may take longer.} & lower the cruise speed & $v_c$ $16\to11$ & $43.7$ & $8.01$ & $2.53$ & $4.56$ \\
5 & \fb{reduce jerk and reduce steering oscillations} & raise both rate penalties of the MPC cost & $r_{\Delta\delta}$ $6000\to12000$, $r_{\Delta a}$ $30\to90$ & $44.9$ & $7.84$ & $2.24$ & $4.63$ \\
\bottomrule
\end{tabularx}
\caption{Two \fw{} sessions on \texttt{carla\_overtake}: feedback of the driver, interpretation and action of the agent, and measured effect on the tuning route. Jerk is the RMS command jerk in m/s$^3$ and TTC is the minimum same-lane time-to-collision.} %
\label{tab:carla-iterations}
\end{table}

\paragraph*{Fast driver.}
The first feedback sentence from the human operator (\fb{I want to drive faster...}) produced the largest single effect on the ego vehicle's behaviour with respect to the baseline. The agent  identified the `corner gate' parameter as the reason why the ego vehicle remained behind the first slower vehicle for $22$\,s, and lowered $f_{\mathrm{zone}}$ to $0.87$. The first pass then started at $6.5$\,s on the initial straight road segment instead of after the corner (Fig.~\ref{fig:carla-traces}), the path completion time (Finish) fell by $6.2$\,s, and, because the ego vehicle no longer alternated between closing in and waiting, the command jerk fell by $16\%$ and the minimum time-to-collision (TTC) rose from $2.3$ to $3.6$\,s. The second sentence doubled the trigger distance, with a small measured effect (finish time change $-0.2$\,s), because the pass already started as early as the geometry of the route allows. The third and fourth sentences raised the speed on the straight road segments, through $v_c$ and $q_v$, and in the corner, through $a^{\max}_{\mathrm{lat}}$, for a final finish time of $30.8$\,s ($-22\%$) and a mean speed of $11.4$\,m/s ($+28\%$). The command jerk rose in iteration~3, as the driver had allowed (\fb{I don't mind a firmer ride}) and as the hypothesis of the agent predicted, and fell again in iteration~4. For four feedback sentences that all asked for more speed, the agent thus acted on four different levers in the path planner and MPC: the corner gate, the trigger distance, the cruise speed, and the lateral-acceleration preference, each time after the previous one had stopped limiting the pace.
Overall, the finish time decreased with respect to the baseline, satisfying the \emph{fast} driving preference.

\paragraph*{Cautious driver.}
The first two sentences (\fb{Keep a bigger gap...}, \fb{Only overtake when...})  were interpreted as intended but had little measurable effect on this route. A larger following gap delayed the first pass by $0.5$\,s and cost $1.3$\,s, and raising $f_{\mathrm{zone}}$ to $1.3$ changed nothing, because both passes already took place on the long straight road segment after the corner, the only place where the gate parameter allows them. The third sentence had the largest effect: with the parameter $d_{\mathrm{pass}}=14$\,m (the distance before the pass) the ego vehicle was still in the passing lane when it reached the second slower vehicle, and passed both vehicles in a single manoeuvre (Fig.~\ref{fig:carla-traces}, bottom). Since it never re-entered the gap between the two vehicles, the minimum TTC rose from $2.2$ to $4.0$\,s, and the finish time fell by $2.9$\,s. This was contrary to the hypothesis of the agent, which predicted a small increase, but still consistent with the request of the driver of having a slower speed. Then, lowering the cruise speed $v_c$ to $11$\,m/s capped the maximum speed at $11.2$\,m/s.  In response to the last feedback, which requested reducing the jerk and steering oscillations, the agent doubled the steering-rate penalty and tripled the jerk penalty in the MPC cost. The command jerk fell by a further $11\%$, but the RMS steering rate rose by $10\%$, from $0.159$ to $0.175$\,rad/s, so that only half of the request was served. In iterations~4 and~5, the ego vehicle decelerated at $-19$ and $-27$\,m/s$^2$ for about $0.3$\,s at the corner junction, against a commanded deceleration of $2$\,m/s$^2$, with a small cross-track error, $12$\,m to the lead vehicle, and no contact; we attribute this event to the simulator rather than to the controller, and it adds about $2$\,s to the finish time of these two runs.

\paragraph*{Comparison with the baseline.}
Table~\ref{tab:carla-final} compares the final metrics of the two drivers with respect to the baseline path planner and MPC. The two driving preferences ended on opposite sides of the baseline in terms of path completion time and mean speed $\bar{v}$, as intended, while both improved on it in command jerk, speed-tracking error, and minimum TTC. The closing-in and waiting behind the first vehicle that the baseline exhibits was worse on all these metrics than either an early, committed pass or a patient single manoeuvre. 

\begin{table}[t]
\centering
\footnotesize
\begin{tabular}{@{}lrrr@{}}
\toprule
Metric & Baseline  & Fast, final & Cautious, final \\
\midrule
Path completion time (s) & $39.5$  & $\mathbf{30.8}$ ($-22\%$) & $44.9$ ($+14\%$) \\
Mean speed (m/s) & $8.88$ & $\mathbf{11.41}$ ($+28\%$) & $7.84$ ($-12\%$) \\
Maximum speed (m/s) & $15.7$ & $18.8$ & $10.9$ \\
RMS command jerk (m/s$^3$) & $3.53$  & $2.89$ ($-18\%$) & $\mathbf{2.24}$ ($-37\%$) \\
RMS steering rate (rad/s) & $0.185$  & $0.181$ & $0.175$ \\
RMS speed error (m/s) & $2.37$  & $1.51$ & $1.30$ \\
Minimum same-lane TTC (s) & $2.34$  & $3.78$ & $\mathbf{4.63}$ \\
First pass starts at (s) [route position (m)] & $22.0$ [$137$] & $4.2$ [$14$] & $25.8$ [$153$] \\
\bottomrule
\end{tabular}
\caption{Baseline and final metrics of the main sessions on the \texttt{carla\_overtake} tuning route.}
\label{tab:carla-final}
\end{table}

\begin{table}[t]
\centering
\footnotesize
\begin{tabular}{@{}llcccccc@{}}
\toprule
Driver & Route (length) & Vehicles & Overtakes & Finish (s) & $\bar v$ (m/s) & Min.\ TTC (s) & Contact \\
\midrule
Fast &  $515$\,m & $4$ & $3/4$ & $46.0$ & $11.2$ & $3.26$ & none \\
Cautious & $836$\,m & $5$ & $3/5$ & $107.3$ & $7.8$ & $3.67$ & none \\
\bottomrule
\end{tabular}
\caption{Final metrics of the  \texttt{carla\_overtake} sessions on the held-out routes, run once without the agent after the \fw{} campaigns. }
\label{tab:carla-heldout}
\end{table}

\paragraph*{Held-out routes.}
Table~\ref{tab:carla-heldout} reports the final metrics of the two drivers, run once without the agent on new Town01 routes with four or five slower vehicles. No run produced a collision or violated the road boundaries, and every run reached the finish line.  
The mean speeds, $\bar{v}=11.2$\,m/s for the fast driver and $\bar{v}=7.8$\,m/s for the cautious one, are also consistent with the two driving styles.
 Since the held-out routes differ from the tuning route in length, geometry, and traffic, their metrics are not directly comparable with those of Table~\ref{tab:carla-final}; in particular, the held-out evaluation tests whether the driving style transfers to unseen routes, not whether its numerical values are reproduced.
In addition to the tests reported here, the code repository \repolink{https://github.com/my-rice/acta-agentic-control/tree/master/carla_overtake} provides further evaluations on the tuning route under varied qualitative user feedback. Together, these experiments confirm that \fw{} can translate natural-language input into controller parameters that produce the intended closed-loop vehicle behaviour.

\subsection{Qualitative tuning of a neural controller for multi-quadrotor crossing with collision avoidance (\texttt{nanodrone})}
\label{sec:results:nanodrone}

In this case study, the plant consists of four Bitcraze Crazyflie 2.0 quadrotors simulated using MuJoCo XLA (MJX)~\citep{deepmind2026mjx} in an enclosed three-dimensional simulation environment  (Fig.~\ref{fig:orca-scene}, right). The task is to fly the
 nanodrones to opposing target positions in a two-way crossing scenario while avoiding fixed hazards, namely three box pillars and six floating obstacles, and collisions with one another. Throughout the experiments, collisions denote geometric intersections and clearance violations rather than actual simulated contacts. Each $9$\,s episode ($T=360$ steps) is one realization of random initial-state offsets from a nominal position and velocity disturbances during flight.

The system is first pre-stabilized by a weak outer-loop position proportional--derivative (PD) controller.
The final high-level control command combines this action with a learned
performance-boosting correction~\citep{furieri2024learning} using  a Recurrent Equilibrium Network (REN)~\citep{revay_wang2024ren}. 
The REN is trained on an episode cost (Eq.~\eqref{eq:cf_loss} in Appendix~\ref{app:nanodrone}) that combines state-tracking and control-effort terms with soft penalties on inter-drone distance, obstacle vicinity, and arena-boundary crossing, and its parameters are optimized by backpropagating the finite-horizon objective through the simulated closed loop.
Collision avoidance is treated as a performance criterion rather than a hard constraint in the selection protocol described in Eq.~\eqref{eq:qual_selection}.

\paragraph*{Campaign protocol.}
At each iteration, the candidate and incumbent are evaluated on the same design realizations, with matching initial conditions and disturbance sequences. Following a pairwise comparison approach similar to preference-based controller calibration~\citep{bemporad2021glisp}, the operator is presented with a paired-evidence package. This 
consists of trajectory plots and videos from deterministically selected realizations, specifically a representative run and the most difficult one for the  pair (the \emph{hard case}). It also provides  aggregate metrics over the design set, including goal distance, obstacle and inter-drone clearance, and control effort. None of these metrics or their weighted combination is used as the only criterion for selection. Instead, the operator provides free-form feedback based on the evidence and the campaign goal, from which the LLM agent infers the decision on the candidate.

Due to the high computational cost of the task, each candidate is trained once ($r=1$) with the same training seed, for two hours of wall-clock time.
The agent may modify a set of controller and training parameters, such as loss weights, the aggregation of episode costs, pre-stabilizer gains and limits, REN scalings and sizes, and optimizer settings, whereas the controller and training code are frozen. %
Further details on this case study are given in Appendix~\ref{app:nanodrone}.

\paragraph*{Search trace.}

\begin{figure}[t]
\centering
\includegraphics[width=\linewidth]{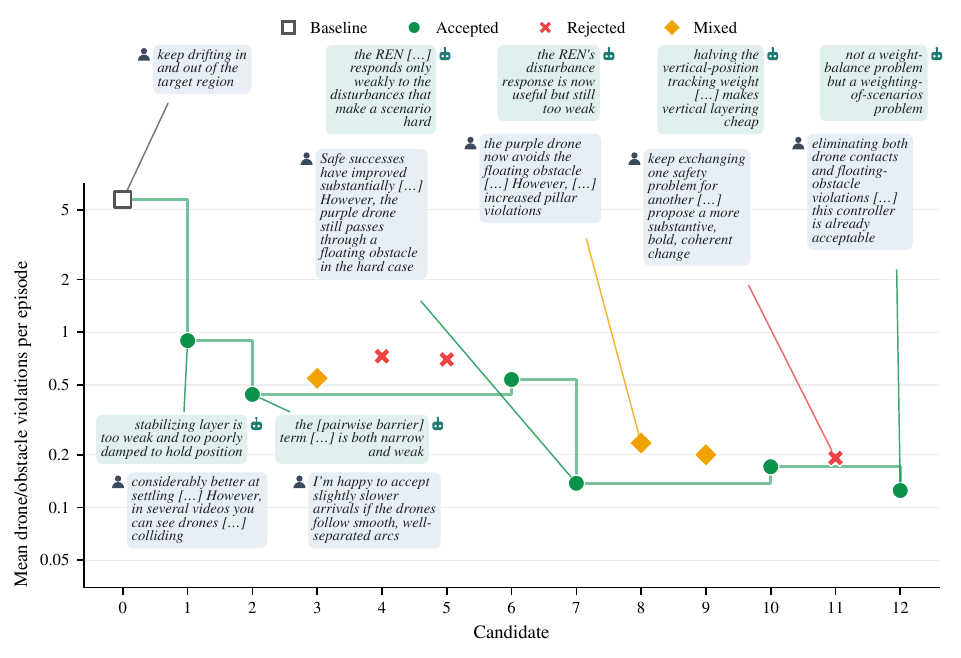}
\caption{Search trace of the human-guided \fw{} campaign on \texttt{nanodrone}: mean drone and obstacle violations per 
episode of each candidate on the design set ($N=240$, logarithmic scale); the green line is the incumbent. 
For six of the twelve candidates, \agIcon~quotes the agent's hypothesis that led to that 
candidate and \opIcon~the operator's feedback on it; for the baseline, \opIcon~is the operator's initial assessment. Quotes are lightly edited for clarity and brevity.}
\label{fig:nanodrone-trace}
\end{figure}

\begin{figure}[t]
\centering
\includegraphics[width=0.975\linewidth]{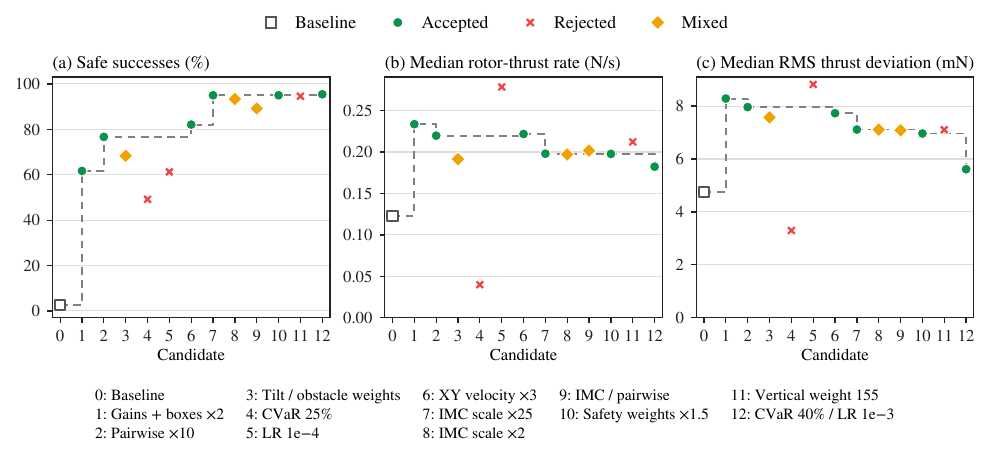}
\caption{Design-set diagnostics of every candidate of the single-training-seed human-guided campaign on \texttt{nanodrone}, evaluated on the fixed design set ($N=240$). Panels show (a) the fraction of safe successes, (b) the median rotor-thrust rate, (c) the median RMS thrust deviation; metrics are defined in Table~\ref{tab:nanodrone-results}. The dashed line is the incumbent, while labels give the modification introduced at each iteration.}
\label{fig:nanodrone-diagnostics}
\end{figure}

Figures~\ref{fig:nanodrone-trace} and~\ref{fig:nanodrone-diagnostics} show the search trace, which comprises $12$ agent-proposed candidates and $13$ rounds of human feedback, including the initial baseline assessment. %
Six candidates were accepted, three were rejected, and three received mixed judgments (decisions akin to \texttt{keep}, \texttt{discard} and \texttt{tie}, respectively), in which case the incumbent was retained and the feedback informed the following proposals.
After the baseline round, the operator noted that the drones approached their target areas, but did not settle reliably. Only $21.7\%$ of design-set episodes settled, and a drone was observed passing through a pillar. After the first feedback, 
candidate~1 proposed by the agent strengthened the pre-stabilizing layer, increasing the attitude and position feedback gains, damping, and maximum tilt, and doubled the pillar penalty. With these changes, the drones settled in all design-set episodes, raising the safe-success rate, but
the operator saw the purple and orange drones colliding in the rollout videos. The operator nevertheless accepted the candidate and asked the agent to improve flight safety.
Candidate~2 increased the pairwise-distance barrier weight tenfold, which eliminated inter-drone collisions while preserving reliable settling; it was also accepted.

The operator then stated a preference between conflicting goals, allowing slower arrivals to obtain smooth, well-separated arcs.
None of the next three proposals, however, meaningfully improved on the incumbent.
A lower maximum tilt gave slightly smoother motion but fewer safe successes, and was judged mixed (candidate~3). Replacing the average of the training objective with Conditional Value-at-Risk (CVaR)~\citep{Rockafellar2000OptimizationOC} over the worst $25\%$ of training realizations made settling slower and less reliable (candidate~4), and a larger learning rate under the mean objective reduced safe successes and increased obstacle violations; both candidates were thus rejected.
The operator attributed the CVaR regression to the fixed training budget: because the CVaR implementation uses all 512 training samples at every update, only about 230 updates fit within the two-hour budget, against about 10\,000 for the mean objective. This hypothesis also motivated the larger learning rate (candidate~5).
The operator then asked the agent to ``step back and reassess the remaining failures'' and to ``distinguish supported explanations from hypotheses'' before proposing the next change.
The agent then tripled the horizontal-velocity weights of the state-tracking loss to penalize excessively fast transits, supporting the operator's preference for smoother arcs (candidate~6). Although violations increased, the operator accepted it, since it settled as reliably as before and with more safe successes ($82.1\%$ against $76.7\%$).

\begin{figure}[t]
\centering
\includegraphics[width=\linewidth]{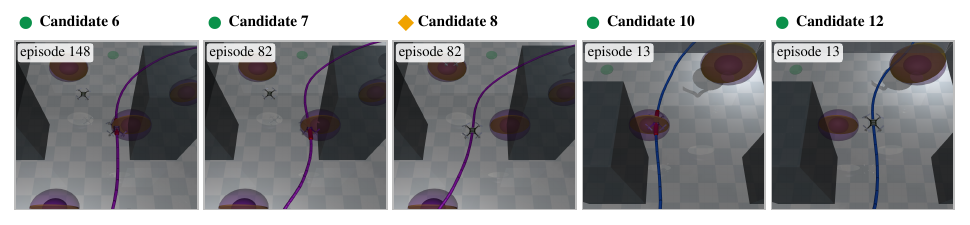}
\caption{Stills from the hard cases of the paired evidence reviewed by the operator for candidates 6, 7, 8, 10 and 12 (\decAcc~accepted, \decMix~tie). 
Episodes are numbered over the $240$ design realizations. The frozen evidence pipeline selects as hard case the 
realization of highest paired difficulty, which follows the remaining failures. The number of design-set episodes with at least one floating-hazard pass-through is $10$, $1$, $0$, $2$ and $0$ for candidates 6, 7, 8, 10 and 12, respectively.
}
\label{fig:nanodrone-hardcase}
\end{figure}

From this point on, the operator's feedback focused on the hard case of the evidence package (Fig.~\ref{fig:nanodrone-hardcase}).
With candidate~6, the purple drone was shown passing through a floating hazard, and the operator therefore asked for better obstacle clearance.
Afterwards, the agent hypothesized that the REN responded weakly to the disturbances that make a scenario hard, and scaled its Internal Model Control (IMC) residual input by a factor of $25$, so that the disturbance information carried by the residual was no longer negligible (candidate~7). 
This reduced the episodes with a floating-hazard violation from $10$ to $1$ and raised safe successes to $95.0\%$; it was accepted, and we include it as an intermediate result in the later analysis, because 
it translates operator feedback into a non-trivial change and already performs well mid-campaign.
The one remaining pass-through became the new hard case (episode 82), and the operator pointed to it next.
The following three candidates further adjusted the strength of the IMC-residual input and the safety penalties, and traded one metric against another without a clear overall improvement: each resolved the pass-through of episode 82, but failures appeared elsewhere.
The first two were judged mixed, but their results informed the third, which the operator accepted despite more inter-drone violations, since it resolved the purple drone's encounter while preserving safe successes and smooth motion (candidate~10). 
Its hard case, however, showed a new pass-through by the blue drone (episode 13). 

One more weight adjustment (candidate~11), halving the vertical-position tracking weight, eliminated the drone contacts, but introduced new obstacle violations and was rejected. 
The operator noted that the candidates kept ``exchanging one safety problem for another'' and asked for a more substantive change.
The agent hypothesized that the remaining failures were related to the weighting of realizations, rather than to a parameter balance problem, and revisited the two early-campaign rejected directions on the evolved incumbent (candidate~12): it applied CVaR aggregation over the worst $40\%$ of realizations to the configuration of candidate~10, and raised the learning rate to address the budget limitation suspected for CVaR earlier. 
It eliminated inter-drone and floating-obstacle violations and lowered the command effort, while all design-set episodes still settled reliably. The operator judged the controller ``already acceptable'', and we report it as the final controller.
A rejection therefore applies to a proposal on a specific incumbent rather than to the direction itself, and the final controller results from revisiting earlier rejections on an evolved incumbent, rather than from a sequence of strict improvements in every metric.

\begin{figure}[t]
\centering
\includegraphics[width=0.9\linewidth]{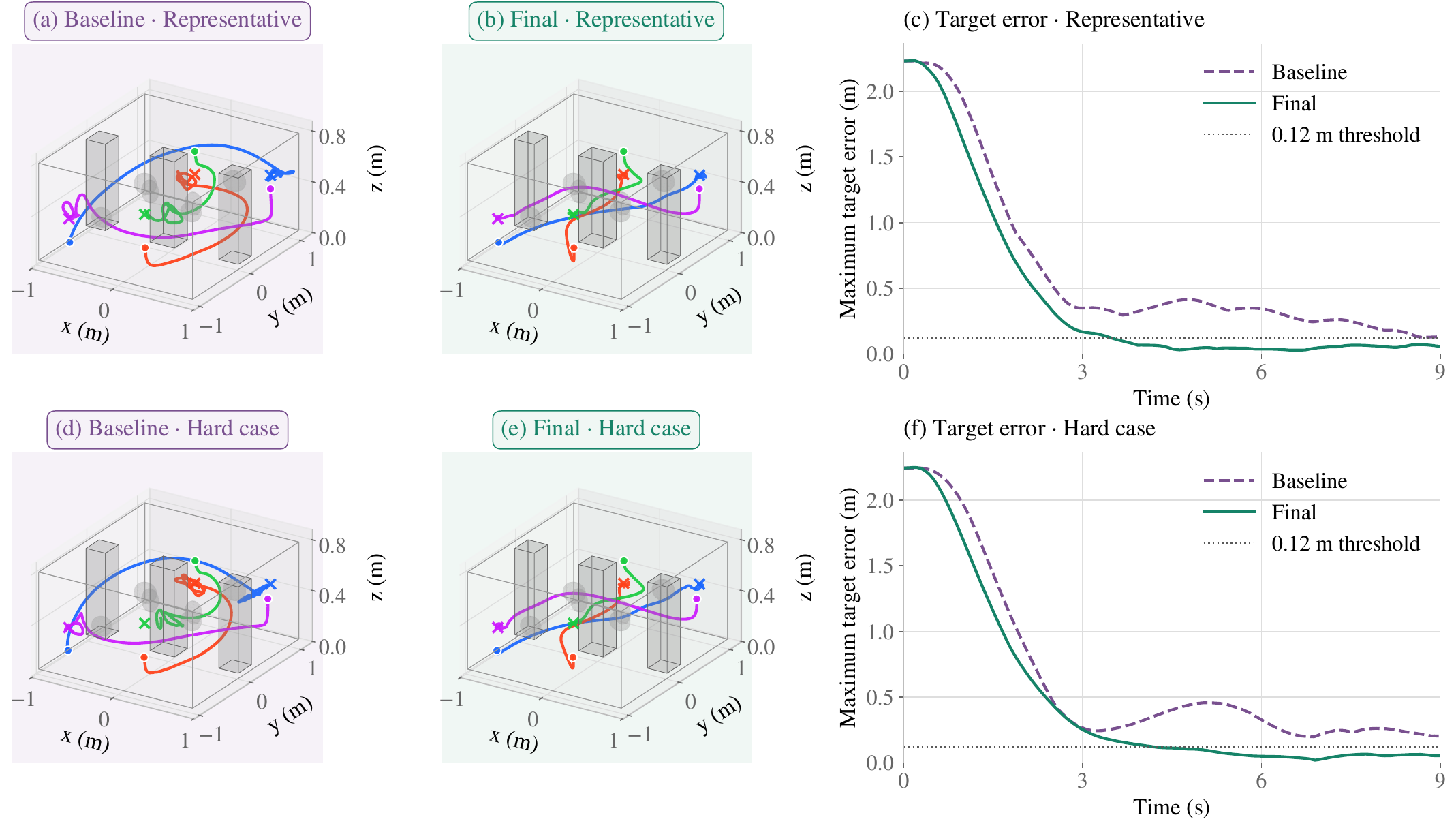}
\caption{Baseline and final (candidate~12) \texttt{nanodrone} controllers, using identical initial conditions and disturbances, on a representative held-out realization (top) and a hard case (bottom). Left and centre: vehicle trajectories; circles mark initial positions and crosses mark target positions. Right: maximum target error across the four drones; the horizontal line denotes the $0.12$\,m settling tolerance. Videos of the realizations \nanodronevideos.}
\label{fig:nanodrone-held}
\end{figure}

\paragraph*{Held-out behaviour.}
Figure~\ref{fig:nanodrone-held} compares the initial baseline controller and the final tuned controller on a medium-difficulty realization and a harder case. The most notable change is the settling behaviour, with the final controller’s drones remaining close to their targets after arrival, while the baseline drones produce irregular trajectories near the targets. The crossing paths also change: the blue drone originally followed a high vertical arc, but is optimized to follow a lower, smoother path through the opposite gate. The green, purple, and orange drones, which share a gate under the baseline, now pass on opposite sides of the central pillar. Additionally, in the harder case, the baseline green and blue drones fail to reach the target area.

While the search trace values refer to the campaign's single training seed, Table~\ref{tab:nanodrone-results} reports design and held-out results over three training seeds for the baseline, the intermediate controller (candidate~7), and the final controller (candidate~12). Both tuned controllers considerably improve task performance over the baseline in all metrics, except the two thrust diagnostics. They settle in nearly all realizations of both sets, raise mean safe successes from 1.5\% and 2.3\% to at least 92\%, reduce the median settling time from the 9\,s cap to about 3.5\,s, and reduce violations by more than an order of magnitude. The final controller has a better safe-success rate on the design set (95.4\% against 93.3\% from candidate~7), which generalizes almost perfectly to held-out data (95.1\%), while candidate~7 drops to 92.0\%. Their settling times are similar, with candidate~7 having a slight advantage. The design-to-held-out gap of the violations is higher for candidate~12 (0.094 to 0.222, against 0.199 to 0.227), leading to nearly identical held-out violation counts. However, the final controller shows an RMS thrust deviation about 16\% lower than candidate~7 (about 26\% higher than the baseline), whereas the median rotor-thrust rates of the tuned controllers are nearly equal on held-out data ($0.207\pm0.022$ versus $0.210 \pm 0.014$\,N/s). %

\begin{table}[t]
\centering
\footnotesize
\setlength{\tabcolsep}{4pt}
\resizebox{\linewidth}{!}{
\begin{tabular}{@{}lcccccc@{}}
\toprule
 & \multicolumn{3}{c}{Design} & \multicolumn{3}{c}{Held-out} \\
\cmidrule(lr){2-4}
\cmidrule(l){5-7}
 & Baseline & \shortstack{Early\\(cand. 7)} & \shortstack{Final\\(cand. 12)}
 & Baseline & \shortstack{Early\\(cand. 7)} & \shortstack{Final\\(cand. 12)} \\
\midrule
Safe successes (\%) $\uparrow$
 & $1.5\ (\pm 1.0)$ & $93.3\ (\pm 4.0)$ & $\boldsymbol{95.4\ (\pm 1.7)}$
 & $2.3\ (\pm 2.1)$ & $92.0\ (\pm 2.7)$ & $\boldsymbol{95.1\ (\pm 1.3)}$ \\
Median settling time (s) $\downarrow$
 & $9.00^{\dagger}\ (\pm 0.00)$ & $\boldsymbol{3.41\ (\pm 0.01)}$ & $3.52\ (\pm 0.09)$
 & $9.00^{\dagger}\ (\pm 0.00)$ & $\boldsymbol{3.43\ (\pm 0.03)}$ & $3.54\ (\pm 0.05)$ \\
Mean drone/obstacle violations $\downarrow$
 & $5.692\ (\pm 0.097)$ & $0.199\ (\pm 0.159)$ & $\boldsymbol{0.094\ (\pm 0.027)}$
 & $5.830\ (\pm 1.059)$ & $0.227\ (\pm 0.065)$ & $\boldsymbol{0.222\ (\pm 0.042)}$ \\
\midrule
Median RMS thrust deviation (mN) $\downarrow$
 & $\boldsymbol{4.80\ (\pm 0.04)}$ & $7.23\ (\pm 0.21)$ & $6.10\ (\pm 0.44)$
 & $\boldsymbol{4.80\ (\pm 0.04)}$ & $7.20\ (\pm 0.21)$ & $6.07\ (\pm 0.45)$ \\
Median rotor-thrust rate (N/s) $\downarrow$
 & $\boldsymbol{0.138\ (\pm 0.013)}$ & $0.210\ (\pm 0.015)$ & $0.208\ (\pm 0.022)$
 & $\boldsymbol{0.138\ (\pm 0.013)}$ & $0.210\ (\pm 0.014)$ & $0.207\ (\pm 0.022)$ \\
\bottomrule
\end{tabular}}
\caption{Controller diagnostics for the human-guided \fw{} campaign on \texttt{nanodrone}, reported as mean ($\pm$ sample SD) over three training seeds, including the seed used during the campaign.
Each controller is evaluated on 240 design and 192 held-out realizations. Candidate~7 is an intermediate accepted controller; candidate 12 is the selected final controller. Bold entries indicate the best distinct mean within each metric and split.
Safe successes require all four vehicles to remain within $0.12$\,m of their targets through the remaining episode while satisfying all clearance checks.
Violation counts are the number of violating drone-drone and drone-obstacle pairs summed over timesteps and averaged over episodes, excluding arena boundaries.
Thrust metrics use the rotor thrusts $f_t$ applied after the attitude controller, mixer and saturation:
RMS thrust deviation is the root mean square of their deviation from hover over timesteps and the 16 rotors,
and rotor-thrust rate is the mean of $\lvert f_{t+1}-f_t\rvert/\Delta t$, with $\Delta t = 0.025$\,s.
Medians are taken across episodes, then averaged across training seeds.
$^{\dagger}$Nonsettling episodes are capped at the $9$\,s horizon.}
\label{tab:nanodrone-results}
\end{table}

Under larger initial-position variability, stronger velocity disturbances, and both changes combined, the final controller retains safe-success rates between $75.3\%$ and $88.0\%$, against at most $3.3\%$ for the baseline, while outperforming candidate~7 in both safe successes and violations (Table~\ref{tab:nanodrone-sensitivity} in Appendix~\ref{app:nanodrone-sensitivity}).

\section{Discussion and conclusions}
\label{sec:disc}
\label{sec:conclusion}

This paper presented \fw{}, a framework in which an LLM agent configures a controller by editing its implementation, while the task specification, the evaluation pipeline, the hard constraints, and the held-out evaluation remain outside its reach. The desired behaviour is conveyed either by an operator in plain language or, when available, by a scalar design cost, in which case a candidate is accepted only if it improves on the incumbent by more than the variability across training seeds.  It is tested on three independent case studies for which \fw{}  (i) improved a reinforcement-learning policy for in-hand cube reorientation beyond random search and Bayesian optimization with one third of their training runs, (ii) tuned an MPC and a path planner to achieve two distinct driving styles from a few sentences of driver feedback, and (iii) produced a learned multi-quadrotor controller that settles and avoids obstacle violations in $95\%$ of held-out episodes ($2\%$ for the initial configuration), through free-form feedback on observed behaviour rather than on parameter values.

For both tuning modes, the evaluation pipeline in \fw{} remains fixed: in quantitative tuning, the agent cannot modify the evaluation metric; in qualitative tuning, it cannot alter the evaluation scenarios or the protocol used to generate and present evidence to the operator.
 However, it cannot eliminate all sources of bias. For example, the LLM may have encountered similar tasks or established control designs during pretraining. No evaluation protocol can fully rule out this possibility. Consequently, the search process itself may not be reproducible, even with the same task and repository. Nevertheless, the selected controller is fully specified by its committed configuration and can be retrained and re-evaluated using the same evaluation pipeline. 
 In qualitative tuning, an additional source of variability is the human operator's feedback. Operator preferences may differ across operators, change over time, or be expressed inconsistently between feedback rounds, and the assessment of the closed-loop behaviour is subject to human error. Moreover, the feedback and the decisions may depend on the specific realizations presented to the operator. While evaluating both the candidate and the incumbent on the same, deterministically selected, realizations can mitigate this bias, it cannot eliminate it.

All artefacts produced during the tuning process can be inspected: the controller is available as source code, each modification is recorded as a commit, and each candidate's results and selection decision are stored in the results table and experiment journal. The journal also records the hypothesis behind each proposed modification and its outcome. Thus, unlike a black-box optimizer that returns only a parameter vector, \fw{} provides an auditable record of the tuning process and the decisions that led to the final controller.

Each result reported in this paper rests on a single campaign per case study, carried out in simulation; repeated campaigns and experiments on hardware are left to future work. Additionally, the qualitative case studies demonstrate the feasibility of configuring controllers through natural-language feedback, but do not demonstrate whether the agent explores the configuration space more efficiently than a control expert. Rather, the advantage of the framework in this context consists in allowing the operator to specify qualitative preferences in closed-loop behaviour without directly modifying the implementation or requiring advanced control expertise.

Finally, \fw{} does not guarantee or seek to find an optimal controller. Instead, the framework ensures that each accepted modification is justified by the evidence available at the time of selection. %

\ifanonymous\else
\section*{Acknowledgements}
The research leading to these results was partially supported by the Swiss Drone and Robotics Centre of the Department of Defence, Civil Protection and Sport, armasuisse S+T under project n\textsuperscript{o}~050-44. The activities of Marco Forgione have been supported by HASLER STIFTUNG under the project ARCADE: Agentic Research for Controller Architecture Discovery and Evaluation.
\fi

\section*{CRediT authorship contribution statement}
\textbf{Davide Risi:} Conceptualization, Methodology, Software, Investigation, Formal analysis, Visualization, Writing -- original draft, Writing -- review \& editing.\par
\textbf{Cristian Brugnara:} Software, Investigation, Formal analysis, Writing -- original draft.\par
\textbf{Manas Mejari:} Software, Investigation, Formal analysis, Writing -- original draft.\par
\textbf{Marco Forgione:} Supervision, Funding acquisition, Writing -- review \& editing.\par
\textbf{Loris Roveda:} Supervision, Funding acquisition, Writing -- review \& editing.\par
\textbf{Dario Piga:} Conceptualization, Supervision, Project administration, Writing -- review \& editing.\par

\section*{Data availability}
\ifanonymous
The code of the framework and the task repositories of the three case studies are available at \repolink{https://github.com/my-rice/acta-agentic-control}. The complete experiment records of the reported campaigns (results tables, search journals, and commit histories) will be released with the public repository.
\else
The code of the framework, the task repositories of the three case studies, and the complete experiment records of the reported campaigns (results tables, search journals, and commit histories) are available at \repolink{https://github.com/my-rice/acta-agentic-control}.
\fi

\section*{Declaration of generative AI and AI-assisted technologies in the manuscript preparation process}

During the preparation of this work the authors used Claude (Anthropic) for language editing and grammatical refinement of the manuscript, and to assist in writing code scripts. After using this tool, the authors reviewed and edited the content as needed and take full responsibility for the content of the published article.

\clearpage

\bibliographystyle{cas-model2-names}

\bibliography{references}

\begin{thebibliography}{39}
\expandafter\ifx\csname natexlab\endcsname\relax\def\natexlab#1{#1}\fi
\providecommand{\url}[1]{\texttt{#1}}
\providecommand{\href}[2]{#2}
\providecommand{\path}[1]{#1}
\providecommand{\DOIprefix}{doi:}
\providecommand{\ArXivprefix}{arXiv:}
\providecommand{\URLprefix}{URL: }
\providecommand{\Pubmedprefix}{pmid:}
\providecommand{\doi}[1]{\href{http://dx.doi.org/#1}{\path{#1}}}
\providecommand{\Pubmed}[1]{\href{pmid:#1}{\path{#1}}}
\providecommand{\bibinfo}[2]{#2}
\ifx\xfnm\relax \def\xfnm[#1]{\unskip,\space#1}\fi
%Type = Inproceedings
\bibitem[{Akiba et~al.(2019)Akiba, Sano, Yanase, Ohta and Koyama}]{optuna}
\bibinfo{author}{Akiba, T.}, \bibinfo{author}{Sano, S.},
  \bibinfo{author}{Yanase, T.}, \bibinfo{author}{Ohta, T.},
  \bibinfo{author}{Koyama, M.}, \bibinfo{year}{2019}.
\newblock \bibinfo{title}{Optuna: A next-generation hyperparameter optimization
  framework}, in: \bibinfo{booktitle}{Proceedings of the 25th ACM SIGKDD
  International Conference on Knowledge Discovery \& Data Mining},
  \bibinfo{publisher}{Association for Computing Machinery},
  \bibinfo{address}{New York, NY, USA}. p. \bibinfo{pages}{2623–2631}.
\newblock \URLprefix \url{https://doi.org/10.1145/3292500.3330701},
  \DOIprefix\doi{10.1145/3292500.3330701}.
%Type = Article
\bibitem[{Bemporad and Piga(2021)}]{bemporad2021glisp}
\bibinfo{author}{Bemporad, A.}, \bibinfo{author}{Piga, D.},
  \bibinfo{year}{2021}.
\newblock \bibinfo{title}{Global optimization based on active preference
  learning with radial basis functions}.
\newblock \bibinfo{journal}{Mach. Learn.} \bibinfo{volume}{110},
  \bibinfo{pages}{417–448}.
\newblock \URLprefix \url{https://doi.org/10.1007/s10994-020-05935-y},
  \DOIprefix\doi{10.1007/s10994-020-05935-y}.
%Type = Inproceedings
\bibitem[{Bergstra et~al.(2011)Bergstra, Bardenet, Bengio and K\'{e}gl}]{tpe}
\bibinfo{author}{Bergstra, J.}, \bibinfo{author}{Bardenet, R.},
  \bibinfo{author}{Bengio, Y.}, \bibinfo{author}{K\'{e}gl, B.},
  \bibinfo{year}{2011}.
\newblock \bibinfo{title}{Algorithms for hyper-parameter optimization}, in:
  \bibinfo{editor}{Shawe-Taylor, J.}, \bibinfo{editor}{Zemel, R.},
  \bibinfo{editor}{Bartlett, P.}, \bibinfo{editor}{Pereira, F.},
  \bibinfo{editor}{Weinberger, K.} (Eds.), \bibinfo{booktitle}{Advances in
  Neural Information Processing Systems}, \bibinfo{publisher}{Curran
  Associates, Inc.}. pp. \bibinfo{pages}{2546--2554}.
\newblock \URLprefix
  \url{https://proceedings.neurips.cc/paper_files/paper/2011/file/86e8f7ab32cfd12577bc2619bc635690-Paper.pdf}.
%Type = Article
\bibitem[{Bergstra and Bengio(2012)}]{randomsearch}
\bibinfo{author}{Bergstra, J.}, \bibinfo{author}{Bengio, Y.},
  \bibinfo{year}{2012}.
\newblock \bibinfo{title}{Random search for hyper-parameter optimization}.
\newblock \bibinfo{journal}{Journal of Machine Learning Research}
  \bibinfo{volume}{13}, \bibinfo{pages}{281--305}.
\newblock \URLprefix \url{http://jmlr.org/papers/v13/bergstra12a.html}.
%Type = Article
\bibitem[{Berkenkamp et~al.(2023)Berkenkamp, Krause and
  Schoellig}]{berkenkamp2023safe}
\bibinfo{author}{Berkenkamp, F.}, \bibinfo{author}{Krause, A.},
  \bibinfo{author}{Schoellig, A.P.}, \bibinfo{year}{2023}.
\newblock \bibinfo{title}{Bayesian optimization with safety constraints: safe
  and automatic parameter tuning in robotics}.
\newblock \bibinfo{journal}{Mach. Learn.} \bibinfo{volume}{112},
  \bibinfo{pages}{3713--3747}.
\newblock \URLprefix \url{https://doi.org/10.1007/s10994-021-06019-1},
  \DOIprefix\doi{10.1007/s10994-021-06019-1}.
%Type = Misc
\bibitem[{Bradbury et~al.(2018)Bradbury, Frostig, Hawkins, Johnson, Katariya,
  Leary, Maclaurin, Necula, Paszke, Vander{P}las, Wanderman-{M}ilne and
  Zhang}]{jax2018github}
\bibinfo{author}{Bradbury, J.}, \bibinfo{author}{Frostig, R.},
  \bibinfo{author}{Hawkins, P.}, \bibinfo{author}{Johnson, M.J.},
  \bibinfo{author}{Katariya, Y.}, \bibinfo{author}{Leary, C.},
  \bibinfo{author}{Maclaurin, D.}, \bibinfo{author}{Necula, G.},
  \bibinfo{author}{Paszke, A.}, \bibinfo{author}{Vander{P}las, J.},
  \bibinfo{author}{Wanderman-{M}ilne, S.}, \bibinfo{author}{Zhang, Q.},
  \bibinfo{year}{2018}.
\newblock \bibinfo{title}{{JAX}: Composable transformations of
  {P}ython+{N}um{P}y programs}.
\newblock \bibinfo{howpublished}{\url{https://github.com/jax-ml/jax}}.
%Type = Inproceedings
\bibitem[{Christoph et~al.(2025)Christoph, Eberlein, Katsimalis, Roberti,
  Sympetheros, Vogt, Liconti, Yang, Cangan, Hinchet and Katzschmann}]{orcahand}
\bibinfo{author}{Christoph, C.C.}, \bibinfo{author}{Eberlein, M.},
  \bibinfo{author}{Katsimalis, F.}, \bibinfo{author}{Roberti, A.},
  \bibinfo{author}{Sympetheros, A.}, \bibinfo{author}{Vogt, M.R.},
  \bibinfo{author}{Liconti, D.}, \bibinfo{author}{Yang, C.},
  \bibinfo{author}{Cangan, B.G.}, \bibinfo{author}{Hinchet, R.J.},
  \bibinfo{author}{Katzschmann, R.K.}, \bibinfo{year}{2025}.
\newblock \bibinfo{title}{{ORCA}: An open-source, reliable, cost-effective,
  anthropomorphic robotic hand for uninterrupted dexterous task learning}, in:
  \bibinfo{booktitle}{2025 IEEE/RSJ International Conference on Intelligent
  Robots and Systems (IROS)}, pp. \bibinfo{pages}{8503--8510}.
\newblock \DOIprefix\doi{10.1109/IROS60139.2025.11246681}.
%Type = Inproceedings
\bibitem[{Dosovitskiy et~al.(2017)Dosovitskiy, Ros, Codevilla, Lopez and
  Koltun}]{dosovitskiy2017carla}
\bibinfo{author}{Dosovitskiy, A.}, \bibinfo{author}{Ros, G.},
  \bibinfo{author}{Codevilla, F.}, \bibinfo{author}{Lopez, A.},
  \bibinfo{author}{Koltun, V.}, \bibinfo{year}{2017}.
\newblock \bibinfo{title}{{CARLA}: An open urban driving simulator}, in:
  \bibinfo{booktitle}{Proceedings of the 1st Annual Conference on Robot
  Learning}, \bibinfo{publisher}{PMLR}. pp. \bibinfo{pages}{1--16}.
\newblock \URLprefix
  \url{https://proceedings.mlr.press/v78/dosovitskiy17a.html}.
%Type = Article
\bibitem[{Furieri et~al.(2024)Furieri, Galimberti and
  Ferrari-Trecate}]{furieri2024learning}
\bibinfo{author}{Furieri, L.}, \bibinfo{author}{Galimberti, C.L.},
  \bibinfo{author}{Ferrari-Trecate, G.}, \bibinfo{year}{2024}.
\newblock \bibinfo{title}{Learning to boost the performance of stable nonlinear
  systems}.
\newblock \bibinfo{journal}{IEEE Open Journal of Control Systems}
  \bibinfo{volume}{3}, \bibinfo{pages}{342--357}.
\newblock \DOIprefix\doi{10.1109/OJCSYS.2024.3441768}.
%Type = Misc
\bibitem[{{Google DeepMind}(2026)}]{deepmind2026mjx}
\bibinfo{author}{{Google DeepMind}}, \bibinfo{year}{2026}.
\newblock \bibinfo{title}{{MuJoCo XLA (MJX)}}.
\newblock
  \bibinfo{howpublished}{\url{https://github.com/google-deepmind/mujoco/tree/3.10.0/mjx}}.
%Type = Misc
\bibitem[{Guo et~al.(2024)Guo, Keivan, Syed, Qin, Zhang, Dullerud, Seiler and
  Hu}]{controlagent}
\bibinfo{author}{Guo, X.}, \bibinfo{author}{Keivan, D.}, \bibinfo{author}{Syed,
  U.}, \bibinfo{author}{Qin, L.}, \bibinfo{author}{Zhang, H.},
  \bibinfo{author}{Dullerud, G.}, \bibinfo{author}{Seiler, P.},
  \bibinfo{author}{Hu, B.}, \bibinfo{year}{2024}.
\newblock \bibinfo{title}{{ControlAgent}: Automating control system design via
  novel integration of {LLM} agents and domain expertise}.
\newblock \URLprefix \url{https://arxiv.org/abs/2410.19811},
  \href{http://arxiv.org/abs/2410.19811}{\tt arXiv:2410.19811}.
%Type = Inproceedings
\bibitem[{Hazra et~al.(2025)Hazra, Sygkounas, Persson, Loutfi and
  Martires}]{hazra2025revolve}
\bibinfo{author}{Hazra, R.}, \bibinfo{author}{Sygkounas, A.},
  \bibinfo{author}{Persson, A.}, \bibinfo{author}{Loutfi, A.},
  \bibinfo{author}{Martires, P.Z.D.}, \bibinfo{year}{2025}.
\newblock \bibinfo{title}{{REvolve}: Reward evolution with large language
  models using human feedback}, in: \bibinfo{booktitle}{The Thirteenth
  International Conference on Learning Representations}.
\newblock \URLprefix \url{https://openreview.net/forum?id=cJPUpL8mOw}.
%Type = Article
\bibitem[{Heng et~al.(2025)Heng, Zhao, Wu, Wang, Wu, Wang and
  Dong}]{rosevolution2025}
\bibinfo{author}{Heng, Z.K.}, \bibinfo{author}{Zhao, Z.}, \bibinfo{author}{Wu,
  T.}, \bibinfo{author}{Wang, Y.}, \bibinfo{author}{Wu, M.},
  \bibinfo{author}{Wang, Y.}, \bibinfo{author}{Dong, H.}, \bibinfo{year}{2025}.
\newblock \bibinfo{title}{Boosting universal {LLM} reward design through
  heuristic reward observation space evolution}.
\newblock \bibinfo{journal}{arXiv preprint arXiv:2504.07596}
  \DOIprefix\doi{10.48550/arXiv.2504.07596}.
%Type = Inproceedings
\bibitem[{Huang et~al.(2024)Huang, Vora, Liang and Leskovec}]{mlagentbench}
\bibinfo{author}{Huang, Q.}, \bibinfo{author}{Vora, J.},
  \bibinfo{author}{Liang, P.}, \bibinfo{author}{Leskovec, J.},
  \bibinfo{year}{2024}.
\newblock \bibinfo{title}{{MLAgentBench}: Evaluating language agents on machine
  learning experimentation}, in: \bibinfo{booktitle}{Proceedings of the 41st
  International Conference on Machine Learning}, \bibinfo{publisher}{PMLR}. pp.
  \bibinfo{pages}{20271--20309}.
\newblock \URLprefix \url{https://proceedings.mlr.press/v235/huang24y.html}.
%Type = Article
\bibitem[{Ji et~al.(2026)Ji, Chen, Chen, Zhu, Xu, Groß, Zhou, Cao and
  Zhao}]{ji2026genswarm}
\bibinfo{author}{Ji, W.}, \bibinfo{author}{Chen, H.}, \bibinfo{author}{Chen,
  M.}, \bibinfo{author}{Zhu, G.}, \bibinfo{author}{Xu, L.},
  \bibinfo{author}{Groß, R.}, \bibinfo{author}{Zhou, R.},
  \bibinfo{author}{Cao, M.}, \bibinfo{author}{Zhao, S.}, \bibinfo{year}{2026}.
\newblock \bibinfo{title}{{GenSwarm}: Scalable multi-robot code-policy
  generation and deployment via language models}.
\newblock \bibinfo{journal}{npj Robotics} \bibinfo{volume}{4},
  \bibinfo{pages}{5}.
\newblock \URLprefix \url{https://doi.org/10.1038/s44182-025-00065-w},
  \DOIprefix\doi{10.1038/s44182-025-00065-w}.
%Type = Misc
\bibitem[{Karpathy(2026)}]{autoresearch}
\bibinfo{author}{Karpathy, A.}, \bibinfo{year}{2026}.
\newblock \bibinfo{title}{{autoresearch}: {AI} agents running research on
  single-{GPU} nanochat training automatically}.
\newblock \bibinfo{howpublished}{GitHub repository}.
\newblock \URLprefix \url{https://github.com/karpathy/autoresearch}.
%Type = Article
\bibitem[{Khan et~al.(2026)Khan, Yaqoot, Habel, Mustafa and
  Tsetserukou}]{khan2026agenticrl}
\bibinfo{author}{Khan, R.A.}, \bibinfo{author}{Yaqoot, Y.},
  \bibinfo{author}{Habel, A.A.}, \bibinfo{author}{Mustafa, M.A.},
  \bibinfo{author}{Tsetserukou, D.}, \bibinfo{year}{2026}.
\newblock \bibinfo{title}{{AgenticRL}: Agentic reinforcement learning with
  self-refinement for complex {UAV} navigation}.
\newblock \bibinfo{journal}{arXiv preprint arXiv:2606.03963}
  \DOIprefix\doi{10.48550/arXiv.2606.03963}.
%Type = Inproceedings
\bibitem[{Kingma and Ba(2015)}]{kingma2015adam}
\bibinfo{author}{Kingma, D.P.}, \bibinfo{author}{Ba, J.}, \bibinfo{year}{2015}.
\newblock \bibinfo{title}{Adam: A method for stochastic optimization}, in:
  \bibinfo{booktitle}{International Conference on Learning Representations
  (ICLR)}.
\newblock \URLprefix \url{https://arxiv.org/abs/1412.6980}.
%Type = Inproceedings
\bibitem[{Kobalczyk et~al.(2026)Kobalczyk, Lin, Letham, Zhao, Balandat and
  Bakshy}]{kobalczyk2026lilo}
\bibinfo{author}{Kobalczyk, K.}, \bibinfo{author}{Lin, Z.J.},
  \bibinfo{author}{Letham, B.}, \bibinfo{author}{Zhao, Z.},
  \bibinfo{author}{Balandat, M.}, \bibinfo{author}{Bakshy, E.},
  \bibinfo{year}{2026}.
\newblock \bibinfo{title}{{LILO}: {B}ayesian optimization with natural language
  feedback}, in: \bibinfo{editor}{Zhang, T.}, \bibinfo{editor}{Dudik, M.},
  \bibinfo{editor}{Jaggi, M.}, \bibinfo{editor}{Agarwal, A.},
  \bibinfo{editor}{Li, S.}, \bibinfo{editor}{Schuurmans, D.},
  \bibinfo{editor}{Zhu, J.}, \bibinfo{editor}{Berkenkamp, F.},
  \bibinfo{editor}{Dong, H.}, \bibinfo{editor}{Bietti, A.} (Eds.),
  \bibinfo{booktitle}{Proceedings of the 43rd International Conference on
  Machine Learning}, \bibinfo{publisher}{PMLR}. pp.
  \bibinfo{pages}{59643--59693}.
\newblock \URLprefix
  \url{https://proceedings.mlr.press/v306/kobalczyk26a.html}.
%Type = Inproceedings
\bibitem[{Kong et~al.(2015)Kong, Pfeiffer, Schildbach and
  Borrelli}]{kong2015kinematic}
\bibinfo{author}{Kong, J.}, \bibinfo{author}{Pfeiffer, M.},
  \bibinfo{author}{Schildbach, G.}, \bibinfo{author}{Borrelli, F.},
  \bibinfo{year}{2015}.
\newblock \bibinfo{title}{Kinematic and dynamic vehicle models for autonomous
  driving control design}, in: \bibinfo{booktitle}{IEEE Intelligent Vehicles
  Symposium (IV)}, pp. \bibinfo{pages}{1094--1099}.
\newblock \DOIprefix\doi{10.1109/IVS.2015.7225830}.
%Type = Article
\bibitem[{Lou et~al.(2026)Lou, Shi, Wang, Yu, Wang, Wang and
  Wu}]{lou2026agentstrainer}
\bibinfo{author}{Lou, J.}, \bibinfo{author}{Shi, R.}, \bibinfo{author}{Wang,
  H.}, \bibinfo{author}{Yu, M.M.}, \bibinfo{author}{Wang, Y.},
  \bibinfo{author}{Wang, Q.}, \bibinfo{author}{Wu, W.}, \bibinfo{year}{2026}.
\newblock \bibinfo{title}{Agents trainer: Automatically training multi-agent
  reinforcement learning models for drone swarm using language model-based
  agents}.
\newblock \bibinfo{journal}{IEEE Transactions on Automation Science and
  Engineering} \bibinfo{volume}{23}, \bibinfo{pages}{8992--9006}.
\newblock \DOIprefix\doi{10.1109/TASE.2026.3689345}.
%Type = Article
\bibitem[{Lu et~al.(2026)Lu, Lu, Lange, Yamada, Hu, Foerster, Ha and
  Clune}]{aiscientist}
\bibinfo{author}{Lu, C.}, \bibinfo{author}{Lu, C.}, \bibinfo{author}{Lange,
  R.T.}, \bibinfo{author}{Yamada, Y.}, \bibinfo{author}{Hu, S.},
  \bibinfo{author}{Foerster, J.}, \bibinfo{author}{Ha, D.},
  \bibinfo{author}{Clune, J.}, \bibinfo{year}{2026}.
\newblock \bibinfo{title}{Towards end-to-end automation of {AI} research}.
\newblock \bibinfo{journal}{Nature} \bibinfo{volume}{651},
  \bibinfo{pages}{914--919}.
\newblock \DOIprefix\doi{10.1038/s41586-026-10265-5}.
%Type = Inproceedings
\bibitem[{Ma et~al.(2024)Ma, Liang, Wang, Huang, Bastani, Jayaraman, Zhu, Fan
  and Anandkumar}]{eureka}
\bibinfo{author}{Ma, Y.J.}, \bibinfo{author}{Liang, W.}, \bibinfo{author}{Wang,
  G.}, \bibinfo{author}{Huang, D.A.}, \bibinfo{author}{Bastani, O.},
  \bibinfo{author}{Jayaraman, D.}, \bibinfo{author}{Zhu, Y.},
  \bibinfo{author}{Fan, L.}, \bibinfo{author}{Anandkumar, A.},
  \bibinfo{year}{2024}.
\newblock \bibinfo{title}{Eureka: Human-level reward design via coding large
  language models}, in: \bibinfo{booktitle}{The Twelfth International
  Conference on Learning Representations}.
\newblock \URLprefix \url{https://openreview.net/forum?id=IEduRUO55F}.
%Type = Inproceedings
\bibitem[{Marco et~al.(2016)Marco, Hennig, Bohg, Schaal and
  Trimpe}]{marco2016automatic}
\bibinfo{author}{Marco, A.}, \bibinfo{author}{Hennig, P.},
  \bibinfo{author}{Bohg, J.}, \bibinfo{author}{Schaal, S.},
  \bibinfo{author}{Trimpe, S.}, \bibinfo{year}{2016}.
\newblock \bibinfo{title}{Automatic {LQR} tuning based on {Gaussian} process
  global optimization}, in: \bibinfo{booktitle}{2016 IEEE International
  Conference on Robotics and Automation (ICRA)}, pp. \bibinfo{pages}{270--277}.
\newblock \DOIprefix\doi{10.1109/ICRA.2016.7487144}.
%Type = Article
\bibitem[{Paden et~al.(2016)Paden, Čáp, Yong, Yershov and
  Frazzoli}]{paden2016survey}
\bibinfo{author}{Paden, B.}, \bibinfo{author}{Čáp, M.},
  \bibinfo{author}{Yong, S.Z.}, \bibinfo{author}{Yershov, D.},
  \bibinfo{author}{Frazzoli, E.}, \bibinfo{year}{2016}.
\newblock \bibinfo{title}{A survey of motion planning and control techniques
  for self-driving urban vehicles}.
\newblock \bibinfo{journal}{IEEE Transactions on Intelligent Vehicles}
  \bibinfo{volume}{1}, \bibinfo{pages}{33--55}.
\newblock \DOIprefix\doi{10.1109/TIV.2016.2578706}.
%Type = Article
\bibitem[{Piga and Forgione(2026)}]{asia}
\bibinfo{author}{Piga, D.}, \bibinfo{author}{Forgione, M.},
  \bibinfo{year}{2026}.
\newblock \bibinfo{title}{{ASIA}: An autonomous system identification agent}.
\newblock \bibinfo{journal}{IEEE Control Systems Letters} \bibinfo{volume}{10},
  \bibinfo{pages}{2251--2256}.
\newblock \DOIprefix\doi{10.1109/LCSYS.2026.3717047}.
%Type = Article
\bibitem[{Piga et~al.(2019)Piga, Forgione, Formentin and Bemporad}]{PiFoFoBe19}
\bibinfo{author}{Piga, D.}, \bibinfo{author}{Forgione, M.},
  \bibinfo{author}{Formentin, S.}, \bibinfo{author}{Bemporad, A.},
  \bibinfo{year}{2019}.
\newblock \bibinfo{title}{Performance-oriented model learning for data-driven
  {MPC} design}.
\newblock \bibinfo{journal}{IEEE Control Systems Letters} \bibinfo{volume}{3},
  \bibinfo{pages}{577--582}.
\newblock \DOIprefix\doi{10.1109/LCSYS.2019.2913347}.
%Type = Book
\bibitem[{Rawlings et~al.(2017)Rawlings, Mayne and Diehl}]{rmd2017}
\bibinfo{author}{Rawlings, J.B.}, \bibinfo{author}{Mayne, D.Q.},
  \bibinfo{author}{Diehl, M.M.}, \bibinfo{year}{2017}.
\newblock \bibinfo{title}{Model Predictive Control: Theory, Computation, and
  Design}.
\newblock \bibinfo{edition}{2nd} ed., \bibinfo{publisher}{Nob Hill Publishing},
  \bibinfo{address}{Madison, WI}.
%Type = Article
\bibitem[{Revay et~al.(2024)Revay, Wang and Manchester}]{revay_wang2024ren}
\bibinfo{author}{Revay, M.}, \bibinfo{author}{Wang, R.},
  \bibinfo{author}{Manchester, I.R.}, \bibinfo{year}{2024}.
\newblock \bibinfo{title}{Recurrent equilibrium networks: Flexible dynamic
  models with guaranteed stability and robustness}.
\newblock \bibinfo{journal}{IEEE Transactions on Automatic Control}
  \bibinfo{volume}{69}, \bibinfo{pages}{2855--2870}.
\newblock \DOIprefix\doi{10.1109/TAC.2023.3294101}.
%Type = Article
\bibitem[{Rockafellar and Uryasev(2000)}]{Rockafellar2000OptimizationOC}
\bibinfo{author}{Rockafellar, R.T.}, \bibinfo{author}{Uryasev, S.},
  \bibinfo{year}{2000}.
\newblock \bibinfo{title}{Optimization of conditional value-at-risk}.
\newblock \bibinfo{journal}{Journal of Risk} \bibinfo{volume}{2},
  \bibinfo{pages}{21--41}.
\newblock \DOIprefix\doi{10.21314/JOR.2000.038}.
%Type = Inproceedings
\bibitem[{Rueda et~al.(2026)Rueda, Cramer, Hellgardt and
  Mercang{\"o}z}]{processctrl2026}
\bibinfo{author}{Rueda, A.}, \bibinfo{author}{Cramer, E.},
  \bibinfo{author}{Hellgardt, K.}, \bibinfo{author}{Mercang{\"o}z, M.},
  \bibinfo{year}{2026}.
\newblock \bibinfo{title}{An {LLM}-driven workflow for automated process
  control strategy generation and tuning from dynamic process models}, in:
  \bibinfo{booktitle}{2026 IEEE 31st International Conference on Emerging
  Technologies and Factory Automation (ETFA)}, pp. \bibinfo{pages}{1--8}.
\newblock \DOIprefix\doi{10.1109/ETFA68377.2026.11725005}.
%Type = Article
\bibitem[{Schulman et~al.(2017)Schulman, Wolski, Dhariwal, Radford and
  Klimov}]{ppo}
\bibinfo{author}{Schulman, J.}, \bibinfo{author}{Wolski, F.},
  \bibinfo{author}{Dhariwal, P.}, \bibinfo{author}{Radford, A.},
  \bibinfo{author}{Klimov, O.}, \bibinfo{year}{2017}.
\newblock \bibinfo{title}{Proximal policy optimization algorithms}.
\newblock \bibinfo{journal}{arXiv preprint arXiv:1707.06347}
  \DOIprefix\doi{10.48550/arXiv.1707.06347}.
%Type = Inproceedings
\bibitem[{Todorov et~al.(2012)Todorov, Erez and Tassa}]{todorov2012mujoco}
\bibinfo{author}{Todorov, E.}, \bibinfo{author}{Erez, T.},
  \bibinfo{author}{Tassa, Y.}, \bibinfo{year}{2012}.
\newblock \bibinfo{title}{{MuJoCo}: A physics engine for model-based control},
  in: \bibinfo{booktitle}{2012 IEEE/RSJ International Conference on Intelligent
  Robots and Systems}, pp. \bibinfo{pages}{5026--5033}.
\newblock \DOIprefix\doi{10.1109/IROS.2012.6386109}.
%Type = Misc
\bibitem[{Wang et~al.(2026)Wang, Li, Zhang and Ren}]{aics2026}
\bibinfo{author}{Wang, H.}, \bibinfo{author}{Li, W.}, \bibinfo{author}{Zhang,
  J.}, \bibinfo{author}{Ren, L.}, \bibinfo{year}{2026}.
\newblock \bibinfo{title}{{AI} control scientist: {LLM}-driven agentic system
  for automated control design}.
\newblock \URLprefix \url{https://arxiv.org/abs/2608.26780},
  \href{http://arxiv.org/abs/2608.26780}{\tt arXiv:2608.26780}.
%Type = Inproceedings
\bibitem[{Xie et~al.(2024)Xie, Zhao, Wu, Liu, Luo, Zhong, Yang and
  Yu}]{text2reward}
\bibinfo{author}{Xie, T.}, \bibinfo{author}{Zhao, S.}, \bibinfo{author}{Wu,
  C.H.}, \bibinfo{author}{Liu, Y.}, \bibinfo{author}{Luo, Q.},
  \bibinfo{author}{Zhong, V.}, \bibinfo{author}{Yang, Y.}, \bibinfo{author}{Yu,
  T.}, \bibinfo{year}{2024}.
\newblock \bibinfo{title}{{Text2Reward}: Reward shaping with language models
  for reinforcement learning}, in: \bibinfo{booktitle}{The Twelfth
  International Conference on Learning Representations}.
\newblock \URLprefix \url{https://openreview.net/forum?id=tUM39YTRxH}.
%Type = Inproceedings
\bibitem[{Yoon et~al.(2026)Yoon, Hong, Jung, Park, Kim, Lim, Lee, Kim and
  Lee}]{loam2026}
\bibinfo{author}{Yoon, D.}, \bibinfo{author}{Hong, S.}, \bibinfo{author}{Jung,
  W.}, \bibinfo{author}{Park, J.}, \bibinfo{author}{Kim, G.H.},
  \bibinfo{author}{Lim, W.}, \bibinfo{author}{Lee, S.}, \bibinfo{author}{Kim,
  S.H.}, \bibinfo{author}{Lee, K.}, \bibinfo{year}{2026}.
\newblock \bibinfo{title}{Designing observation and action models for efficient
  reinforcement learning with {LLM}s}, in: \bibinfo{editor}{Zhang, T.},
  \bibinfo{editor}{Dudik, M.}, \bibinfo{editor}{Jaggi, M.},
  \bibinfo{editor}{Agarwal, A.}, \bibinfo{editor}{Li, S.},
  \bibinfo{editor}{Schuurmans, D.}, \bibinfo{editor}{Zhu, J.},
  \bibinfo{editor}{Berkenkamp, F.}, \bibinfo{editor}{Dong, H.},
  \bibinfo{editor}{Bietti, A.} (Eds.), \bibinfo{booktitle}{Proceedings of the
  43rd International Conference on Machine Learning},
  \bibinfo{publisher}{PMLR}. pp. \bibinfo{pages}{149608--149641}.
\newblock \URLprefix \url{https://proceedings.mlr.press/v306/yoon26b.html}.
%Type = Article
\bibitem[{Zakka et~al.(2026)Zakka, Liao, Yi, {Le Lay}, Sreenath and
  Abbeel}]{mjlab}
\bibinfo{author}{Zakka, K.}, \bibinfo{author}{Liao, Q.}, \bibinfo{author}{Yi,
  B.}, \bibinfo{author}{{Le Lay}, L.}, \bibinfo{author}{Sreenath, K.},
  \bibinfo{author}{Abbeel, P.}, \bibinfo{year}{2026}.
\newblock \bibinfo{title}{{mjlab}: A lightweight framework for
  {GPU}-accelerated robot learning}.
\newblock \bibinfo{journal}{arXiv preprint arXiv:2601.22074}
  \DOIprefix\doi{10.48550/arXiv.2601.22074}.
%Type = Misc
\bibitem[{Zakka et~al.(2022)Zakka, Tassa and {MuJoCo Menagerie
  Contributors}}]{menagerie2022github}
\bibinfo{author}{Zakka, K.}, \bibinfo{author}{Tassa, Y.},
  \bibinfo{author}{{MuJoCo Menagerie Contributors}}, \bibinfo{year}{2022}.
\newblock \bibinfo{title}{{MuJoCo Menagerie: A collection of high-quality
  simulation models for MuJoCo}}.
\newblock \URLprefix \url{http://github.com/google-deepmind/mujoco_menagerie}.
%Type = Article
\bibitem[{Zhu et~al.(2022)Zhu, Piga and Bemporad}]{zhu2022cglisp}
\bibinfo{author}{Zhu, M.}, \bibinfo{author}{Piga, D.},
  \bibinfo{author}{Bemporad, A.}, \bibinfo{year}{2022}.
\newblock \bibinfo{title}{{C-GLISp}: Preference-based global optimization under
  unknown constraints with applications to controller calibration}.
\newblock \bibinfo{journal}{IEEE Transactions on Control Systems Technology}
  \bibinfo{volume}{30}, \bibinfo{pages}{2176--2187}.
\newblock \DOIprefix\doi{10.1109/TCST.2021.3136711}.

\end{thebibliography}

\clearpage
\appendix
\section{Detailed description of the case studies}
\setcounter{equation}{0}\renewcommand{\theequation}{\thesection.\arabic{equation}}
\setcounter{table}{0}\renewcommand{\thetable}{\thesection.\arabic{table}}
\setcounter{figure}{0}\renewcommand{\thefigure}{\thesection.\arabic{figure}}
\label{app:cases}

\subsection{In-hand cube reorientation (\texttt{orca\_inhand})}
\label{app:orca}

\paragraph*{Plant and episodes.}
The $17$ actuated joints of the hand are one wrist joint, four thumb joints, and three joints on each of the other four fingers. Each joint is driven by a position servo with fixed proportional and derivative gains, and a zero action of the policy holds the grasp posture. The cube has an edge length of $4.4$\,cm and a mass of $40$\,g.

At the start of each episode, the joints are reset to the grasp posture with a uniform jitter of $\pm0.05$\,rad, and the cube is placed at its rest pose in the palm with a horizontal jitter of $\pm4$\,mm and a yaw drawn uniformly from $[-\pi,\pi]$. After an unscored settling window of $0.3$\,s, the policy receives $N_g=4$ target yaws $\psi^{\star}_g\sim\mathcal{U}[-0.6,0.6]$\,rad, each held for $0.8$\,s. An episode thus lasts $T=175$ control steps, of which the $160$ steps after the settling window form the scored set $\mathcal{T}_s$. A drop does not terminate the episode, so every episode contributes the same number of scored steps.

\paragraph*{Selection metric.}
Since the cube is invariant under rotations of $\pi/2$ about the vertical axis, its yaw error at step $t$ in episode $m$ is folded by this symmetry,
\begin{equation}
e^{m}_t = \delta^{m}_t - \tfrac{\pi}{2}\operatorname{round}\!\left(\tfrac{2}{\pi}\,\delta^{m}_t\right),
\qquad
\delta^{m}_t = \psi^{m}_t - \psi^{\star,m}_t,
\end{equation}
where $\psi^{m}_t$ is the measured yaw of the cube, so that $|e^{m}_t|\leq\pi/4$. Over a batch of $M$ episodes, the selection metric \texttt{reorient\_score} is
\begin{equation}
\begin{aligned}
J_{\mathrm{orca\_inhand}}
={}&
\underbrace{\sqrt{\frac{1}{M|\mathcal{T}_s|}\sum_{m=1}^{M}\sum_{t\in\mathcal{T}_s}\left(e^{m}_t\right)^2}}_{\texttt{orient\_rmse}}
+\lambda_d\,
\underbrace{\frac{1}{M}\sum_{m=1}^{M}\mathbb{1}\!\left[\exists\,t\in\mathcal{T}_s:\ z^{m}_t<z_{\mathrm{drop}}\right]}_{\texttt{drop\_rate}}
\\
&+\lambda_s\,
\underbrace{\frac{1}{M(T-1)n_u}\sum_{m=1}^{M}\sum_{t=1}^{T-1}\left\|u^{m}_t-u^{m}_{t-1}\right\|_1}_{\texttt{action\_slew}},
\end{aligned}
\label{eq:orca-metric}
\end{equation}
with $\lambda_d=1.0$ and $\lambda_s=0.3$. The first term is the root-mean-square folded yaw error over all scored steps. The second is the fraction of episodes in which the cube height $z^{m}_t$, relative to the environment origin, falls below $z_{\mathrm{drop}}=-0.03$\,m at any scored step. The third is the mean absolute change per step and per joint of the $n_u=17$ actions $u^{m}_t$ of the deterministic policy. Since $\lambda_d$ exceeds the largest possible value of the first term, $\pi/4$, a drop cannot be compensated for by a lower yaw error in the other episodes. The steady-state error over the final $0.4$\,s of each goal, the fraction of goals reached within $0.15$\,rad without a drop, and the settling time after each goal switch are logged as secondary metrics but are not used for selection.

\paragraph*{Evaluation.}
The design ($M=1024$) and held-out ($M=2048$) batches are generated from fixed seeds, so the evaluation of a given policy is deterministic and the standard error $\operatorname{se}$ reflects only the variability of training. The baseline configuration was measured independently at the start of each of the two campaigns, yielding $\widehat{V}=0.312$ and $0.317$; the difference is smaller than the standard error of either measurement.

\paragraph*{Initial configuration and editable components.}
The observations of the initial policy are the joint positions and velocities, the position, orientation, and angular velocity of the cube relative to the hand, the target yaw, the folded yaw error, and the previous action. Its reward combines a Gaussian kernel on the folded yaw error (reorientation), a Gaussian kernel on the displacement of the cube from its rest pose (grasp keeping), and an action-rate penalty; an $L_1$ penalty on the yaw error is implemented but disabled. Besides the components listed in Section~\ref{sec:case:orca-inhand}, the actuator limits, the servo gains, the scale of the action offsets, and the grasp posture are frozen; the agent may change the action interface only if the effective scale of the joint offsets is preserved.

\paragraph*{Parametric search space.}
\label{app:orca:param}
The six dimensions of $\Theta_{\mathrm{par}}$ are the width of the reorientation kernel, the weight and width of the grasp-keeping kernel, the weight of the action-rate penalty, the magnitude of the $L_1$ yaw penalty, and the PPO target KL divergence. A parameter with baseline value $b$ is sampled log-uniformly in $[b/8,\,8b]$, the smallest range that contains the largest multiplicative change accepted in previous agentic campaigns. The magnitude of the $L_1$ penalty, which is zero in the baseline, is sampled log-uniformly in $[0.02,\,4]$.

\subsection{Overtake in CARLA with MPC and path planner (\texttt{carla\_overtake})}\label{app:carla_overtake}

\emph{Plant and controller:} The plant is a Lincoln MKZ passenger car in the CARLA 0.9.16 simulator. The goal of this case study is to configure a path planner and an MPC to overtake slower cars. The driving preference is specified by a human operator.

\emph{Path planner~\citep{paden2016survey}:}
A path planner, acting as a reference governor, produces at every time step a reference window of $N_h+1$ samples of position, heading, speed, and lateral corridor bounds along the route, where $N_h$ denotes the MPC prediction horizon. Its speed profile is computed from the route curvature $\kappa_i$ in three passes: a corner cap $v_i\leq\min\big(v_c,\sqrt{a^{\max}_{\mathrm{lat}}/\kappa_i}\big)$, a backward pass that brakes before corners, and a forward pass that bounds the re-acceleration, the last two with the longitudinal acceleration limit $a^{\max}_{\mathrm{long}}$ ($\rm m/s^2$), where $v_c$ ($\rm m/s$) is the cruise speed and $a^{\max}_{\mathrm{lat}}$ ($\rm m/s^2$) the preferred lateral acceleration. A finite-state machine (follow, lane change out, pass, lane change back, settle) shifts the reference laterally by a cosine ramp, whose length increases with speed so that the peak lateral acceleration of the ramp does not exceed $a^{\max}_{\mathrm{lat}}$. A pass starts when a slower vehicle in the ego lane is closer than a speed-dependent trigger distance, lower-bounded by the distance  $d_{\mathrm{trig}}$ ($\rm m$), and only if a corner gate predicts that the straight road ahead is long enough to complete the manoeuvre; the required length is scaled by the factor $f_{\mathrm{zone}}\in[0.7,1.5]$, so that $f_{\mathrm{zone}}<1$ accepts passes on shorter straights. The return lane change starts once the ego vehicle is $d_{\mathrm{pass}}$ metres ahead of the passed vehicle and the predicted gap to the next vehicle is at least $d_{\mathrm{ret}}$ metres.

\emph{Model Predictive Control:}
The baseline MPC tracks the reference generated by the path planner; for prediction, the following kinematic bicycle model is used~\citep{kong2015kinematic}:
\begin{equation}
\begin{aligned}
X_{k+1}&=X_k+v_k\cos\psi_k\,\Delta t, &\qquad Y_{k+1}&=Y_k+v_k\sin\psi_k\,\Delta t,\\
\psi_{k+1}&=\psi_k-\frac{v_k}{L}\tan\delta_k\,\Delta t, &\qquad v_{k+1}&=v_k+a_k\,\Delta t,
\end{aligned}
\label{eq:carla-bicycle}
\end{equation}
with state $x_k=[X_k,Y_k,\psi_k,v_k]^{\top} \in \mathbb{R}^{4}$ consisting of the vehicle's position, heading angle, and speed. The input $u_k=[\delta_k,a_k]^{\top} \in \mathbb{R}^{2}$ is the steering angle and acceleration, and  $L=2.86$\,m is the wheelbase. The minus sign in the heading angle update follows from the left-handed world frame of CARLA. 
With cross-track error $e_k$ and heading error $\vartheta_k$ with respect to the reference window, the MPC minimizes the following cost over a horizon of $N_h$ steps,
\begin{equation}
\begin{aligned}
J_{\mathrm{MPC}}={}&\sum_{k=0}^{N_h}\big[q_e e_k^2+q_\psi\vartheta_k^2+q_v(v_k-v_{\mathrm{ref},k})^2\big]
+\sum_{k=0}^{N_h-1}\big[r_\delta\delta_k^2+r_a a_k^2+r_{\Delta\delta}(\delta_k-\delta_{k-1})^2+r_{\Delta a}(a_k-a_{k-1})^2\big]\\
&+w_{\mathrm{obs}}\sum_{j}\sum_{k=0}^{N_h-1}\max\big(1.5-\epsilon_{j,k},0\big)^2+\rho\,(s_{\mathrm{road}}+s_{\mathrm{clr}}),
\end{aligned}
\label{eq:carla-mpc}
\end{equation}
where $\epsilon_{j,k}$ is the normalized elliptical distance to the position of vehicle $j$, predicted at constant velocity, and $s_{\mathrm{road}}$ and $s_{\mathrm{clr}}$ are the slack variables of the road-corridor and obstacle-clearance constraints, which are imposed as exact-penalty soft constraints  together with bounds on the input rates, the speed, and the lateral acceleration. The problem is solved with the SLSQP solver, warm-started from the shifted previous solution. A runtime safety filter, independent of the MPC, clips every command to the actuator limits, limits its rate and its lateral acceleration, and overrides it with braking when the time-to-collision (TTC) to a vehicle in the ego lane falls below $2.5$\,s.

\paragraph*{Editable configuration and agent.}
In this case study, the editable configuration for the agent consists of $21$ parameters reported in Table~\ref{tab:carla-params}. The planner parameters encode behavioural preferences, such as the cruise speed, the following distance, the trigger distance, the preferred lateral acceleration etc., whereas the MPC parameters are the horizon and the weights of~\eqref{eq:carla-mpc}. %
The source code of the path planner, the MPC, the safety filter, the scenario, and the metrics is frozen before the \fw{} campaign. %
This restriction is deliberate, as the feedback of a human driver naturally refers to behaviour, and parameters with a clear behavioural meaning give each sentence a lever to act on, while every safety-relevant component, including the TTC thresholds of the safety filter, remains outside the reach of the agent.

In each \fw{} campaign, the agent, called at each iteration, receives the sentence of the human, the current parameter values with their bounds, the metrics of the baseline and of the incumbent, and a memory table with one row per previous iteration, which records the feedback, the parameter change, the measured effect, and whether the candidate was kept. It returns a structured object with its interpretation of the preference, a hypothesis on which metrics will change and in which direction, and the new values of the planner and MPC parameters. The candidate parameters suggested by the agent are validated against a schema generated from the bounds, so that the agent cannot introduce an unknown parameter. %
In this case study, the agent cannot edit files or run code. Every iteration stores the prompt and response of the agent, the applied parameters, the metrics, and the traces. Each iteration is also committed to a dedicated branch of the task repository, created from the baseline.

\paragraph*{Selection, evaluation, and budget.}
The hard constraints of this task  are that there are no collisions of the ego car with other cars and obstacles.  Any number of overtakes, including none, is admissible, since following the slower vehicles is a legitimate preference of the human driver. A candidate that violates a constraint is reverted automatically. A feasible candidate becomes the incumbent, and whether the change served the preference is judged by the  human, who watches the CARLA video to see how the ego car moves, inspects the traces of speed, steering, and acceleration and the episode metrics, and then types the next feedback sentence in English or ends the campaign. We remark that no scalar metric is used for selection. 

The reported metrics are the  time to complete the path,  the mean and maximum speed, the root-mean-square (RMS) command jerk and steering rate, the RMS speed-tracking error, the minimum same-lane TTC, the minimum body clearance, and the time at which the first pass starts.
The scenario is deterministic, with a fixed seed for the slower vehicles, and the controller is instantiated without training, so that each candidate is evaluated on a single episode. %
After a campaign, the final parameters are run once, without the agent, on  held-out Town01 routes  with four or five slower vehicles. The search budget of \fw{} is not fixed: the driver ends the campaign when satisfied, and an iteration takes a few minutes, mainly dominated by the CARLA simulation.

\begin{table}[t]
\centering
\footnotesize
\setlength{\tabcolsep}{3pt}
\begin{tabular}{@{}lllr@{\hspace{12pt}}lllr@{}}
\toprule
\multicolumn{4}{@{}c}{Path planner} & \multicolumn{4}{c@{}}{MPC} \\
\cmidrule(r{10pt}){1-4}\cmidrule(l){5-8}
 & Parameter to tune & Bounds & Baseline & & Parameter to tune & Bounds & Baseline \\
\midrule
$v_c$ & cruise speed (m/s) & $[1,25]$ & $16$ & $N$ & prediction horizon & $[6,20]$ & $7$ \\
$d_{\mathrm{trig}}$ & pass trigger distance (m) & $[11,120]$ & $18$ & $q_e$ & cross-track weight & $[5,500]$ & $60$ \\
$d_{\mathrm{safe}}$ & following distance (m) & $[5,15]$ & $10$ & $q_\psi$ & heading weight & $[5,300]$ & $30$ \\
$k_{\mathrm{acc}}$ & following gain (1/s) & $[0.05,1.5]$ & $0.4$ & $q_v$ & speed-tracking weight & $[100,5000]$ & $2000$ \\
$L_{\mathrm{lc}}$ & lane-change length (m) & $[8,32]$ & $32$ & $r_\delta$ & steering effort & $[0.1,100]$ & $8$ \\
$L_{\mathrm{ret}}$ & return lane-change length (m) & $[8,32]$ & $32$ & $r_a$ & acceleration effort & $[0.01,20]$ & $1$ \\
$d_{\mathrm{pass}}$ & clearance before return (m) & $[5,15]$ & $10$ & $r_{\Delta\delta}$ & steering-rate penalty & $[10^2,2\cdot10^4]$ & $6000$ \\
$d_{\mathrm{ret}}$ & gap required after return (m) & $[12,30]$ & $15$ & $r_{\Delta a}$ & jerk penalty & $[0.1,200]$ & $30$ \\
$a^{\max}_{\mathrm{lat}}$ & lateral acceleration (m/s$^2$) & $[2.43,5]$ & $3.0$ & $w_{\mathrm{obs}}$ & obstacle weight & $[500,2\cdot10^4]$ & $2500$ \\
$a^{\max}_{\mathrm{long}}$ & longitudinal budget (m/s$^2$) & $[0.2,2.5]$ & $2.5$ & & & & \\
$\sigma_{\mathrm{ot}}$ & overtaking enabled & $\{0,1\}$ & $1$ & & & & \\
$f_{\mathrm{zone}}$ & corner-gate room factor & $[0.7,1.5]$ & $1.0$ & & & & \\
\bottomrule
\end{tabular}
\caption{Editable configuration of \texttt{carla\_overtake}: the $21$ parameters the agent may change, with their hard bounds and baseline values. The path planner parameters affect the speed profile, the overtaking logic, and the lane-change geometry; the MPC parameters enter the cost~\eqref{eq:carla-mpc}.}
\label{tab:carla-params}
\end{table}

\subsection{Multi-quadrotor navigation with collision avoidance (\texttt{nanodrone})}\label{app:nanodrone}

\paragraph*{Plant and simulation.}
Each quadrotor $j \in \{1,2,3,4\}$ is
described by the $13$-dimensional state
\begin{equation}
x_t^{(j)}
=
\begin{bmatrix}
p_t^{(j)} \\
q_t^{(j)} \\
v_t^{(j)} \\
\varpi_t^{(j)}
\end{bmatrix}
\in \mathbb{R}^{13},
\end{equation}
where $p_t^{(j)}\in\mathbb{R}^3$ is the world position, $q_t^{(j)}\in\mathbb{R}^4$ is the unit quaternion describing its attitude,
and $v_t^{(j)},\varpi_t^{(j)}\in\mathbb{R}^3$ are its linear and angular velocities. The aggregate state of the four-vehicle system is
therefore $52$-dimensional.

Each quadrotor is underactuated, with six degrees of freedom and a four-dimensional policy command
\begin{equation}
u_t^{(j)}
=
\begin{bmatrix}
f_{\mathrm{col},t}^{(j)} \\
\phi_{\mathrm{cmd},t}^{(j)} \\
\vartheta_{\mathrm{cmd},t}^{(j)} \\
\dot{\psi}_{\mathrm{cmd},t}^{(j)}
\end{bmatrix} \in \mathbb{R}^4,
\end{equation}
including collective thrust, roll and pitch setpoints, and a yaw-rate command. An inner attitude controller and static mixer convert these commands
into the four individual rotor thrusts applied to each vehicle. The system is simulated using MJX, MuJoCo's JAX-based simulation backend~\citep{deepmind2026mjx},
with the Crazyflie models and visual assets derived from MuJoCo Menagerie~\citep{menagerie2022github}. To maintain well-conditioned gradients during training, collision avoidance is handled through soft penalty terms implemented in JAX~\citep{jax2018github, deepmind2026mjx} rather than relying on MuJoCo's contact dynamics. Hence, simulated contacts are disabled.

\paragraph*{Episodes and disturbances.}
The four quadrotors begin at predefined initial positions, and each vehicle's target lies near the starting position of a vehicle on the opposite side, at different altitudes.
At the start of each episode, independent zero-mean Gaussian offsets are added to the initial positions, with per-axis standard deviations $(0.0105,\,0.009,\,0.0045)\,\mathrm{m}$ in the three position coordinates, respectively, while smaller offsets are applied to the initial attitude and velocities. In addition, a disturbance $w_t^{(j)}\in\mathbb{R}^{6}$ is added at each step to the velocity components $(v_t^{(j)},\varpi_t^{(j)})$ of each quadrotor, with
\[
w_t^{(j)} \sim \mathcal{N}\!\left(
  \mathbf{0},\,
  \operatorname{diag}\!\left(
    1.44\times10^{-4},
    1.44\times10^{-4},
    3.6\times10^{-5},
    0,0,0
  \right)
\right).
\]
The disturbances are independent across vehicles and time steps and affect only the linear velocities. Neither collisions nor early arrival at the target terminate the episode.

\paragraph*{Controller.}
The final high-level control command combines the action of the pre-stabilizing PD controller $u^{\mathrm{base}}(x_t)$ a hover feedforward term $u^{\mathrm{hover}}$ that compensates for gravity, and the learned performance-boosting correction,
\begin{equation}
u_t = \mathrm{sat}\big(u^{\mathrm{hover}} + u^{\mathrm{base}}(x_t)
      + \mathcal{M}(\hat w_{0:t})\big),
\label{eq:cf_control}
\end{equation}
where $x_t$ and $u_t$ are the stacked state and command vectors of the four vehicles, saturation $\mathrm{sat}( \cdot )$ keeps the command within defined bounds, $\hat w_{0:t}$ is the sequence of IMC residuals, which carry the initial noise and flight disturbance information, and $\mathcal{M}$ is the free operator of the IMC parametrization, represented by the REN.
The IMC residuals in~\eqref{eq:cf_control} are $\hat w_t = x_t - \hat x_t$, where $\hat x_t$ is predicted by stepping an
exact copy of the system from $x_{t-1}$ with the same command. The prediction model is
initialized at the target state $\bar x$, so that $\hat w_0 = x_0 - \bar x$, while for $t \geq 1$ the  residual recovers the velocity disturbances $w_t^{(j)}$.
The REN has a 24-dimensional recurrent state and a 24-unit equilibrium layer. Before entering the REN, $\hat w_t$ is scaled and clipped, then added to a learnable input schedule (zero for $t \ge T$), both preserving the $\ell_2$-stability of $\mathcal{M}$.

\paragraph*{Training and evaluation.}
The training cost of an episode is
\begin{equation}
L = \frac{1}{T}\sum_{t=0}^{T-1}\Big(\|e_t\|_Q^2 + \lambda_u\|u_t\|^2
+ \sum_{h} \lambda_h\,\varphi_h(p_t)\Big) + \lambda_T\|e_T\|_Q^2,
\label{eq:cf_loss}
\end{equation}
where $e_t$ is the deviation of the aggregate state from the targets, with a quaternion error, $Q$ is
diagonal, and $\varphi_h$, with $h \in \{\mathrm{ca}, \mathrm{ell}, \mathrm{box}, \mathrm{bnd}\}$,
are soft penalties on inter-vehicle distance (Collision Avoidance), on proximity to the six floating ellipsoids and to the three box pillars, and on crossing the arena boundary. All penalty weights and entries of $Q$ may be edited by the agent. %
For each candidate configuration, the REN parameters are optimized by backpropagating the finite-horizon training objective through the simulated closed loop, since the entire episode, including the controller and the simulated dynamics, is part of the JAX computational graph~\citep{jax2018github, deepmind2026mjx}. Each candidate is trained on a training set of $N_{\mathrm{train}}=512$ realizations, and evaluated on a fixed design set of $N=240$ realizations (three evaluation seeds, each with $80$), while the held-out set contains $N_{\mathrm{held}}=192$ realizations, both independent of the training set. The REN controller is optimized with Adam~\citep{kingma2015adam}, using minibatches of $16$ realizations, with gradients accumulated over the full training set for CVaR. All training experiments in this task are conducted on an NVIDIA RTX PRO 500 Blackwell Generation Laptop GPU, with two hours of wall-clock time.
At evaluation time a violation is counted at each time step in which two vehicles are closer than 0.1125\,m, a vehicle's centre lies inside a floating ellipsoid, or inside a pillar enlarged by the vehicle radius and a 0.012\,m clearance. The only hard constraints are protocol checks applied to every run, such as finite trajectories and command sequences, or commands within their bounds.
The representative and hard cases of Fig.~\ref{fig:nanodrone-held} are selected from the final controller's held-out episodes by a score that combines final target error, settling time and violations: the median-score episode is the representative case, and the highest-score one is the hard case.

\paragraph*{Editable and frozen components.}
The editable parameters (declared in \texttt{candidate\_config.yaml}) include state-tracking, control-effort, separation, and obstacle-avoidance loss weights; the choice of how episode costs are aggregated (e.g., by taking the mean or using CVaR); pre-stabilizer gains and limits; inner attitude PD gains; REN input/output gains and scalings; REN state and layer sizes; the learning rate; and the batch size.
The frozen set includes the \texttt{nanodrone} plant model, task geometry and target positions, initial-condition and disturbance distributions, actuator and mixer
interfaces, design and held-out test sets, and the paired-evidence protocol.

\paragraph*{Sensitivity to increased variability.}
\label{app:nanodrone-sensitivity}
To assess sensitivity beyond the nominal held-out distribution, the frozen controllers were evaluated on realizations with larger initial-position variability, stronger velocity disturbances, and both changes combined (Table~\ref{tab:nanodrone-sensitivity}). Across the three seeds, the final controller retains safe-success rates of $88.0\pm1.4\%$, $84.4\pm3.6\%$, and $75.3\pm2.0\%$, respectively, compared with $3.3\pm1.5\%$, $0.2\pm0.3\%$, and $0.2\pm0.3\%$ for the baseline. The 19.8-percentage-point decrease in safe-success rate with both perturbations compared with the nominal held-out value of $95.1\%$ indicates sensitivity to high additional variability. Median settling times remain near or below 4\,s and violation counts remain much lower than those of the baseline. 
Compared to candidate~7, the final controller achieves higher mean safe-success rates and fewer mean violations under all three scenarios, especially when initial-position variability is increased. It also has lower median RMS thrust deviation and comparable rotor-thrust rate, as in the nominal cases.

\begin{table}[t]
\centering
\footnotesize
\setlength{\tabcolsep}{3pt}
\renewcommand{\arraystretch}{1.12}

\begin{tabular}{@{}lccc@{}}
\toprule
Metric
& Baseline
& \shortstack[c]{Early\\(cand. 7)}
& \shortstack[c]{Final\\(cand. 12)} \\
\midrule

\multicolumn{4}{@{}l}{\textbf{Initial-position std. $\times 4$}} \\
\addlinespace[2pt]

Safe successes (\%) $\uparrow$
& $3.3\ (\pm 1.5)$
& $79.9\ (\pm 3.0)$
& $\boldsymbol{88.0\ (\pm 1.4)}$ \\

Median settling time (s) $\downarrow$
& $9.00^{\dagger}\ (\pm 0.00)$
& $\boldsymbol{3.49\ (\pm 0.03)}$
& $3.60\ (\pm 0.07)$ \\

Mean drone/obstacle violations $\downarrow$
& $6.677\ (\pm 1.108)$
& $0.915\ (\pm 0.132)$
& $\boldsymbol{0.549\ (\pm 0.081)}$ \\

\addlinespace[3pt]

Median RMS thrust deviation (mN) $\downarrow$
& $\boldsymbol{4.80\ (\pm 0.04)}$
& $7.17\ (\pm 0.21)$
& $6.02\ (\pm 0.46)$ \\

Median rotor-thrust rate (N/s) $\downarrow$
& $\boldsymbol{0.138\ (\pm 0.013)}$
& $0.210\ (\pm 0.015)$
& $0.207\ (\pm 0.022)$ \\

\addlinespace[4pt]
\midrule

\multicolumn{4}{@{}l}{\textbf{Disturbance std. $\times 1.25$}} \\
\addlinespace[2pt]

Safe successes (\%) $\uparrow$
& $0.2\ (\pm 0.3)$
& $81.2\ (\pm 3.6)$
& $\boldsymbol{84.4\ (\pm 3.6)}$ \\

Median settling time (s) $\downarrow$
& $9.00^{\dagger}\ (\pm 0.00)$
& $\boldsymbol{3.78\ (\pm 0.04)}$
& $3.97\ (\pm 0.17)$ \\

Mean drone/obstacle violations $\downarrow$
& $8.365\ (\pm 1.240)$
& $0.528\ (\pm 0.094)$
& $\boldsymbol{0.432\ (\pm 0.122)}$ \\

\addlinespace[3pt]

Median RMS thrust deviation (mN) $\downarrow$
& $\boldsymbol{4.76\ (\pm 0.04)}$
& $7.25\ (\pm 0.21)$
& $6.23\ (\pm 0.41)$ \\

Median rotor-thrust rate (N/s) $\downarrow$
& $\boldsymbol{0.137\ (\pm 0.013)}$
& $0.217\ (\pm 0.015)$
& $0.221\ (\pm 0.020)$ \\

\addlinespace[4pt]
\midrule

\multicolumn{4}{@{}l}{\textbf{Combined}} \\
\addlinespace[2pt]

Safe successes (\%) $\uparrow$
& $0.2\ (\pm 0.3)$
& $69.8\ (\pm 5.4)$
& $\boldsymbol{75.3\ (\pm 2.0)}$ \\

Median settling time (s) $\downarrow$
& $9.00^{\dagger}\ (\pm 0.00)$
& $\boldsymbol{3.85\ (\pm 0.08)}$
& $4.01\ (\pm 0.14)$ \\

Mean drone/obstacle violations $\downarrow$
& $9.227\ (\pm 1.184)$
& $1.507\ (\pm 0.149)$
& $\boldsymbol{0.939\ (\pm 0.193)}$ \\

\addlinespace[3pt]

Median RMS thrust deviation (mN) $\downarrow$
& $\boldsymbol{4.76\ (\pm 0.04)}$
& $7.21\ (\pm 0.21)$
& $6.17\ (\pm 0.42)$ \\

Median rotor-thrust rate (N/s) $\downarrow$
& $\boldsymbol{0.137\ (\pm 0.013)}$
& $0.217\ (\pm 0.015)$
& $0.220\ (\pm 0.020)$ \\

\bottomrule
\end{tabular}
\caption{Sensitivity of the frozen controllers from the human-guided
\fw{} campaign on \texttt{nanodrone}, reported as mean ($\pm$ sample SD) over the same three training seeds as Table~\ref{tab:nanodrone-results}.
Each controller is evaluated on 192 realizations per condition using
the same base evaluation seed as the nominal held-out evaluation
in Table~\ref{tab:nanodrone-results}, which also defines the metrics.
The initialization condition multiplies only initial-position standard
deviations by four; the disturbance condition multiplies per-step
velocity-disturbance standard deviations by 1.25; the combined condition
applies both changes.
Infeasible initial-position draws are resampled before simulation.
Controller configurations and task geometry are unchanged across conditions.
Bold entries indicate the best displayed result within each metric and
condition; ties are all marked.
$^{\dagger}$Nonsettling episodes are capped at the $9$\,s horizon.}
\label{tab:nanodrone-sensitivity}
\end{table}

\clearpage
\addtocounter{page}{-1}

\end{document}